\documentclass{article} % For LaTeX2e
\usepackage{iclr2027_conference,times}

\usepackage{amsmath,amsfonts,bm}

\def\eqref#1{equation~\ref{#1}}
\def\1{\bm{1}}

\DeclareMathAlphabet{\mathsfit}{\encodingdefault}{\sfdefault}{m}{sl}
\SetMathAlphabet{\mathsfit}{bold}{\encodingdefault}{\sfdefault}{bx}{n}

\usepackage{hyperref}
\usepackage{url}
\usepackage{wrapfig}
\usepackage[table]{xcolor}
\usepackage{booktabs}
\usepackage{graphicx}
\usepackage{tikz}
\usepackage{xcolor}
\usepackage{multirow}
\usepackage{float}
\usepackage[dvipsnames]{xcolor}
\usepackage{pifont}

\usepackage{placeins}
\usepackage{flafter}

\usepackage{hhline}

\newcommand{\circlednum}[1]{%
  \tikz[baseline=-0.6ex]{
    \node[circle, fill=black!10, inner sep=1.5pt, font=\small\bfseries] {#1};
  }%
}

\newcommand{\cmark}{\textcolor{green!60!black}{\ding{51}}}
\newcommand{\xmark}{\textcolor{red}{\ding{55}}}

\definecolor{Red}{RGB}{255,0,0}

\definecolor{mygray}{gray}{.9}
\definecolor{orange}{HTML}{F8A600}
\definecolor{Blue}{RGB}{0,0,255}
\definecolor{rubyred}{HTML}{9B111E}

\newcommand{\blue}[1]{{\color{Blue} #1}}
\newcommand{\figno}[1]{{\color{blue}#1}}

\title{Autoregressive Models Represent Multi-Token Numbers as Place-Scaled Helices}

\author{%
\makebox[\dimexpr\linewidth-2\tabcolsep\relax][c]{%
\normalfont
\begin{tabular}[t]{@{}c@{}}
\textbf{Mukilan Karuppasamy$^{1}$ \quad
Siddesh Choudhary$^{1}$ \quad
Adityan Chembur Gopinathan$^{1}$} \\[3pt]
\textbf{Anirban Chakraborty$^{2}$ \quad
Arjun Jain$^{1}$} \\[6pt]
$^{1}$Fastcode AI \qquad
$^{2}$Department of Computational and Data Sciences, IISc \\[3pt]
\texttt{\{mukilan,siddesh,adityan,arjun\}@fastcode.ai} \\
\texttt{anirban@iisc.ac.in}
\end{tabular}%
}%
}

\usepackage{graphicx}
\usepackage{subcaption}
\makeatletter\@ifundefined{captionof}{\usepackage{capt-of}}{}\makeatother
\iclrfinalcopy % Uncomment for camera-ready version, but NOT for submission.
\begin{document}

\maketitle

\begin{abstract}
Large numbers are often split across multiple tokens by traditional tokenizers in modern Language Models (LM), raising a fundamental question: how are the numerical values represented when no single token corresponds to the entire number? Prior work reads the whole number from one hidden state, usually the last token. We show that this last token correlates with the number but does not causally control the other digits, and therefore in this work we analyse each token's hidden state separately. We find that every token follows the same helical structure, with the period of the helix growing with the token's place. We call this the \textit{\textbf{Place-Scaled Helix}.} It correlates with the number representations better than prior structures, and intervening model activations using it changes the output digit, showing causal relevance. We have analysed the number representation across single-digit and multi-digit tokenizers, LLMs and VLMs, on arithmetic tasks showing a generalized numeric structure for autoregressive language models. 
\end{abstract}

% ============================================================
% INTRODUCTION — Moves 1–5 (Hook, Puzzle, Probe, Gap, Question)
% Moves 6–7 (Approach+Findings, Contributions) to follow.
% TODOs use your preamble's \red{} macro — search source for "TODO".
% Citation keys match intro_references.bib.
% ============================================================

\section{Introduction}

Autoregressive models are now prevalent across a wide range of applications, and their ability to generate and manipulate numerical quantities has played an important role in advancing mathematical reasoning and numerical understanding \citep{brown2020languagemodelsfewshotlearners,cobbe2021trainingverifierssolvemath}. Recent works have shown that fine-tuning LMs on data containing numbers in their ground truth can teach models to represent and use numerical quantities directly, enabling improvements in downstream tasks without an explicit notion of the provenance, structure, or meaning of the numbers involved \citep{levy2025languagemodelsencodenumbers,yuchi2026llmsknownumberssay}. Such numerical capabilities have also benefited domains beyond mathematical reasoning~\citep{mammoth}, including multimodal tasks such as counting~\citep{molmo}, visual question answering~\citep{llava} and object detection~\citep{geochat,o3slm}. This was the motivation for us to find answers to questions such as: \circlednum{1} How do the autoregressive models represent numbers internally? \circlednum{2} Where in the model are the numerical representations formed? \circlednum{3} How do these numerical representations causally affect the downstream task? Having an understanding of how numbers are represented can help us in strategizing the training paradigm better to improve numerical understanding, and in curating numerical datasets that align well with the internal structure of the LM. This is particularly important as current models can exhibit strong mathematical reasoning capabilities while still struggling with even basic numerical operations (Is $9.9 > 9.11$?)~\citep{cookbook}. Understanding the numerical representation could potentially bridge the gap between high-level mathematical reasoning and fundamental numerical understanding.

\begin{figure}[t]
  \centering
  \includegraphics[width=\linewidth]{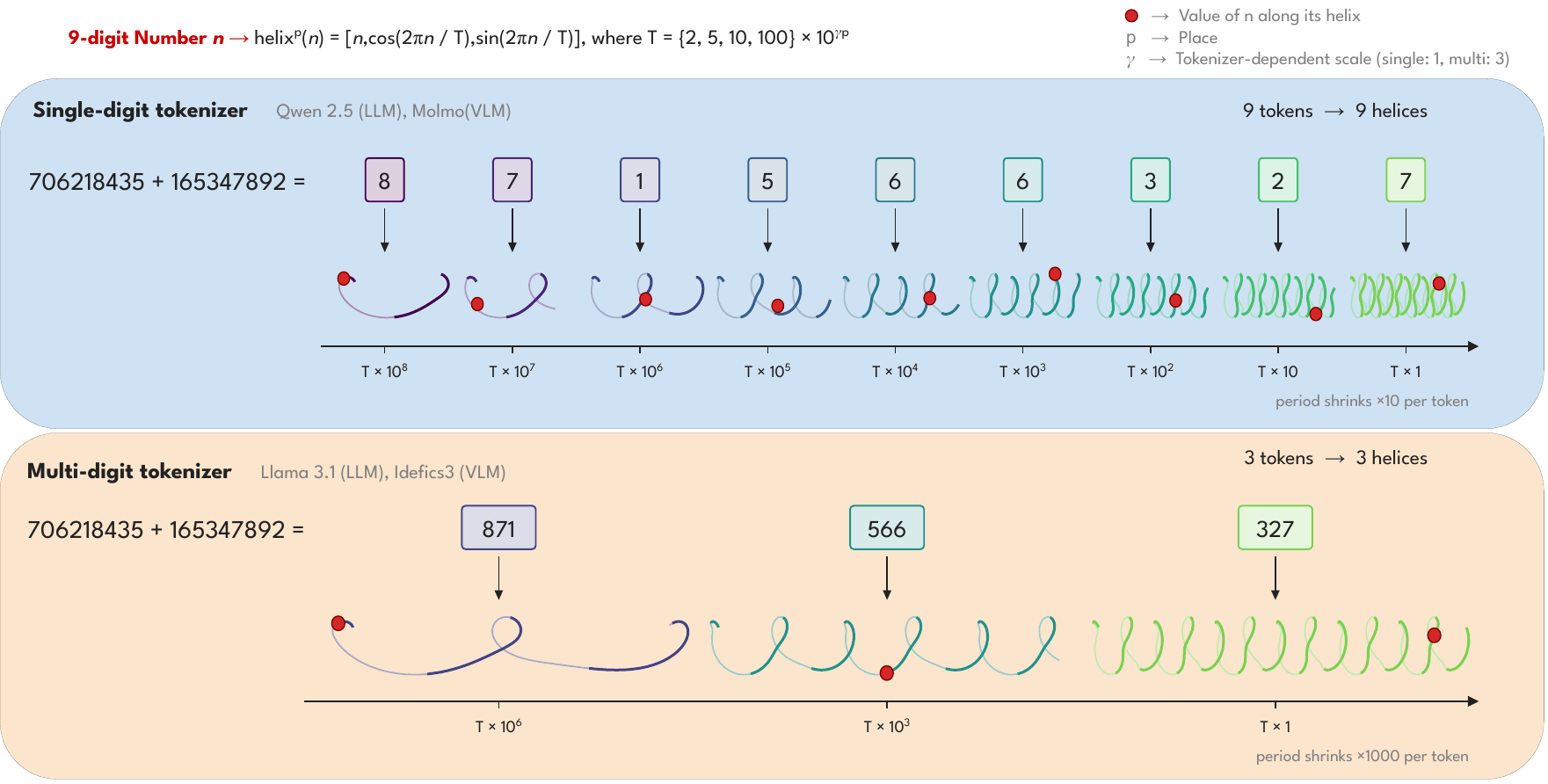}
  \caption{\textbf{Multi-token Number Representation.}  We analysed the 9-digit output $\textit{n}=871566327$ in the addition task of $706218435+$165347892 = \textit{n} . The number representation inside the autoregressive LM, when the numbers are split across tokens, is represented by a helix at each token position. Further, the numeric period of the helix scales with token position starting from the units place (the last token has the highest frequency). Here, we show how a single-digit \textit{(above)} and a multi-digit tokenizer \textit{(below)} model represent a multi-token number.}

%  \caption{\textbf{Multi-token number representation.}  We analysed the 9-digit operand $\textit{n}=165347892$ in the addition task of $706218435+\textit{n}$. The number representation inside the autoregressive LM, when the numbers are split across tokens, is represented by a helix at each token position. Further, the numeric period of the helix scales with token position starting from the units place (the last token has the highest frequency). Here, we show how a single-digit \textit{(above)} and a multi-digit tokenizer \textit{(below)} model represent a multi-token number.}
  \label{fig:teaser}
\end{figure}

\begin{table}[!t]
\centering
\caption{\textbf{Comparison of prior works on number representation.}}
\label{tab:comparison}

\renewcommand{\arraystretch}{0.95}
\setlength{\tabcolsep}{6pt}

\resizebox{0.75\linewidth}{!}{%
\begin{tabular}{l|cccc}
\specialrule{1pt}{0pt}{0pt}

\rowcolor{mygray}
\rule[-1.1ex]{0pt}{3.8ex}%
\textbf{Previous Works} &
\textbf{LLM} &
\textbf{VLM} &
\textbf{Multi-token} &
\textbf{Token-wise geometry} \\

\specialrule{0.5pt}{0pt}{2.5pt}

\cite{levy2025languagemodelsencodenumbers}
& \cmark & \xmark & \xmark & \xmark \\

\cite{zhu2024languagemodelsencodevalue}
& \cmark & \xmark & \cmark & \xmark \\

\cite{kajic2022probing}
& \xmark & \cmark & \xmark & \xmark \\

\cite{kantamneni2025languagemodelsusetrigonometry}
& \cmark & \xmark & \xmark & \xmark \\

\cite{aclpaper}
& \cmark & \xmark & \cmark & \xmark \\

\textbf{Ours}
& \cmark & \cmark & \cmark & \cmark \\

\bottomrule
\end{tabular}%
}
\end{table}

As shown in prior works \citep{levy2025languagemodelsencodenumbers, kantamneni2025languagemodelsusetrigonometry}, aimed to understand how numbers are represented, but they limited their study to numbers represented by a single token, where the entire number is encoded within a single embedding. But in the real world, tokenizers split numbers across tokens; for instance, the multi-digit number 1251 can be split into 125 and 1, becoming multi-token, which breaks the notion of place and value, making it unclear how the model encodes it as a 4-digit number internally. 

To recover the multi-token number representation, prior works used the last token embedding. We show that the final token can be correlated with the entire number, but this does not imply a causal role. When we causally intervene on the last token, it does not affect the numerical behavior. So, instead of analyzing the last token, we study each number token individually and find that each token represents the digit in the form of a helical representation consistent with \citep{kantamneni2025languagemodelsusetrigonometry}, but as we increase the place from units to tens to hundreds, the period of the helix structure scales with position; we call it the Place-Scaled Helix \figno{Fig.~\ref{fig:teaser}}.

We further study when the structure is formed in the model and how it universally fits across LLMs/VLMs and across arithmetic tasks, showing a general structure of numerical representations rather than a model- or task-specific characteristic. Furthermore, we study its causal relevance by intervening on layer activations with that generated with the hypothesized Place-Scaled Helix. These interventions demonstrate that the discovered structure is not merely correlated with numerical values but plays a functional role in the model's downstream numerical behavior. Overall, our findings/contributions on the study of generalized numerical representations for autoregressive models are listed below:

\begin{itemize}
    \item \textbf{Place-Scaled Numerical Representation.}  \figno{\textit{(Sec.~\ref{sec:place-scaled helix})}}
    We identify a common helical representation in LLMs/VLMs for multi-token numbers in
    which the periods at each numerical site scale systematically as $10^p$
    with place $p$.

    \item \textbf{Causal Subspace Evaluation.} \figno{\textit{(Sec.~\ref{sec:Numeric-structure-using-aligned-subspace})}}
    We evaluate numeric structure fits within a trained orthogonal low-dimensional subspace that isolates only numerical quantities. This allows us to evaluate and intervene to check the effect of the proposed structure only for numeric quantities.

    \item \textbf{Generalized Representation Study.} \figno{\textit{(Sec.~\ref{sec:General-number-representation-study})}}
    We perform comprehensive study on both single-digit and multi-digit tokenizers across LLMs and VLMs using a single place-indexed formulation, and evaluate the resulting structure across arithmetic tasks as shown in \figno{Tab. \ref{tab:comparison}}.
\end{itemize}

\section{Related Work}
\label{sec:related}

\paragraph{Geometric representations of numbers.}
\citep{nanda2023grokking} first observed circular Fourier representations in models trained on modular arithmetic, and \citep{zhou2024fourier} found the same Fourier features associated with addition in pretrained LLMs. \citep{kantamneni2025languagemodelsusetrigonometry} unified linear magnitude and periodic structure through a generalized helix, with periods $T \in \{2, 5, 10, 100\}$, and showed that the model uses this helix for addition through the Clock algorithm. \citep{levy2025languagemodelsencodenumbers} identified base-10 circular representations for individual digits, and \citep{kadlcik2025accurate} showed that sinusoidal probes can recover numerical values with high accuracy. These works establish linear and periodic geometry as recurring properties of numerical representations, but they fit it in the full residual stream, where number geometry is mixed with text, operators and, for VLMs, images. We fit within a subspace that isolates numeric content.

\paragraph{Multi-token numerical representations.}
\citep{zhu2024languagemodelsencodevalue} show that the value of a number can be decoded progressively as its tokens are processed, including from intermediate positions, but they characterize the scalar value rather than the geometry at each position. \citep{levy2025languagemodelsencodenumbers} also analyze digit-tokenized numbers, but recover digit information from the final numeric token, and their causal intervention is run on numbers 0--999, which Llama~3 encodes as a single token. Most closely related, \citep{aclpaper} show that preceding pieces of a multi-token number remain recoverable from its final-token representation. This shows that numerical information is retained in a later hidden state, but not that the model reads the number from there, and none of these works test whether intervening on the final token changes the other places. We characterize the hidden state at each numerical site and find that the same helical form holds at every position, with its period scaling with decimal place.

\paragraph{Numbers in Vision-Language Models.}
Prior multimodal work probes how VLMs represent counts read from an image \citep{kajic2022probing, visualcountingbottleneck, hasani2026counting}, but does not characterize the geometry of multi-token numbers that the model generates. We find the same place-scaled helix in both LLMs and VLMs.
\section{Generalised Number Representation}

In this section, we analyze the characteristics of the number representation for single-token numbers and transition to the structure for multi-token number representation.  

\subsection{Setup} We study both the Single-digit Tokenizer: \textit{\textbf{Molmo2-8B (VLM)}}, \textit{\textbf{Qwen2.5-7B-Instruct}}, and Multi-digit Tokenizer: \textit{\textbf{Idefics3-8B (VLM)}}, \textit{\textbf{Llama3.1-8B}}, which have unique embeddings for the numbers [0--9] and [0--999], respectively. We focus only on representing natural numbers, following prior work~\citep{kantamneni2025languagemodelsusetrigonometry}, but we experiment with multi-token numbers. We conduct most of our analysis on the addition task with 9-digit operands and answers (unless otherwise specified), which corresponds to 9 tokens for single-digit tokenizers and 3 tokens for multi-digit tokenizers. All the experiments use the prompt template
\texttt{``Answer with only the number, nothing else. What is \{a\} $\circ$ \{b\} = ''}, where $\circ$ denotes the arithmetic operation. We discuss the characteristics of number representation for multi-token numbers in the following section. The analysis is performed on Molmo2 and Llama3.1. Further results on other models can be found in \textit{Supplementary}. 

\begin{figure}[t]
    \centering
    \begin{subfigure}[b]{0.25\linewidth}
        \centering
        \includegraphics[width=\linewidth]{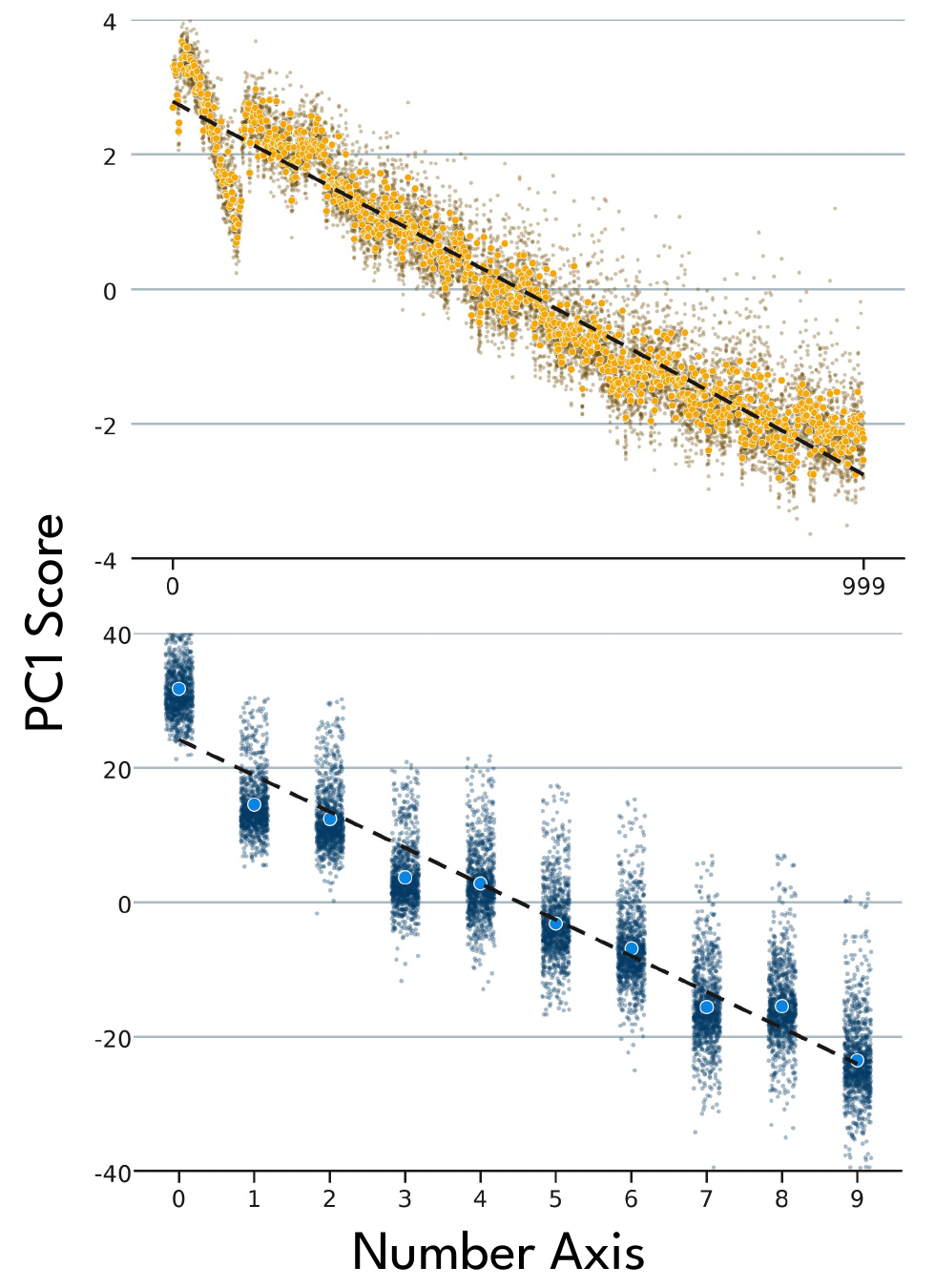}
        
        \label{fig:linearity}
    \end{subfigure}
    \hfill
    \begin{subfigure}[b]{0.30\linewidth}
        \centering
        \includegraphics[width=\linewidth]{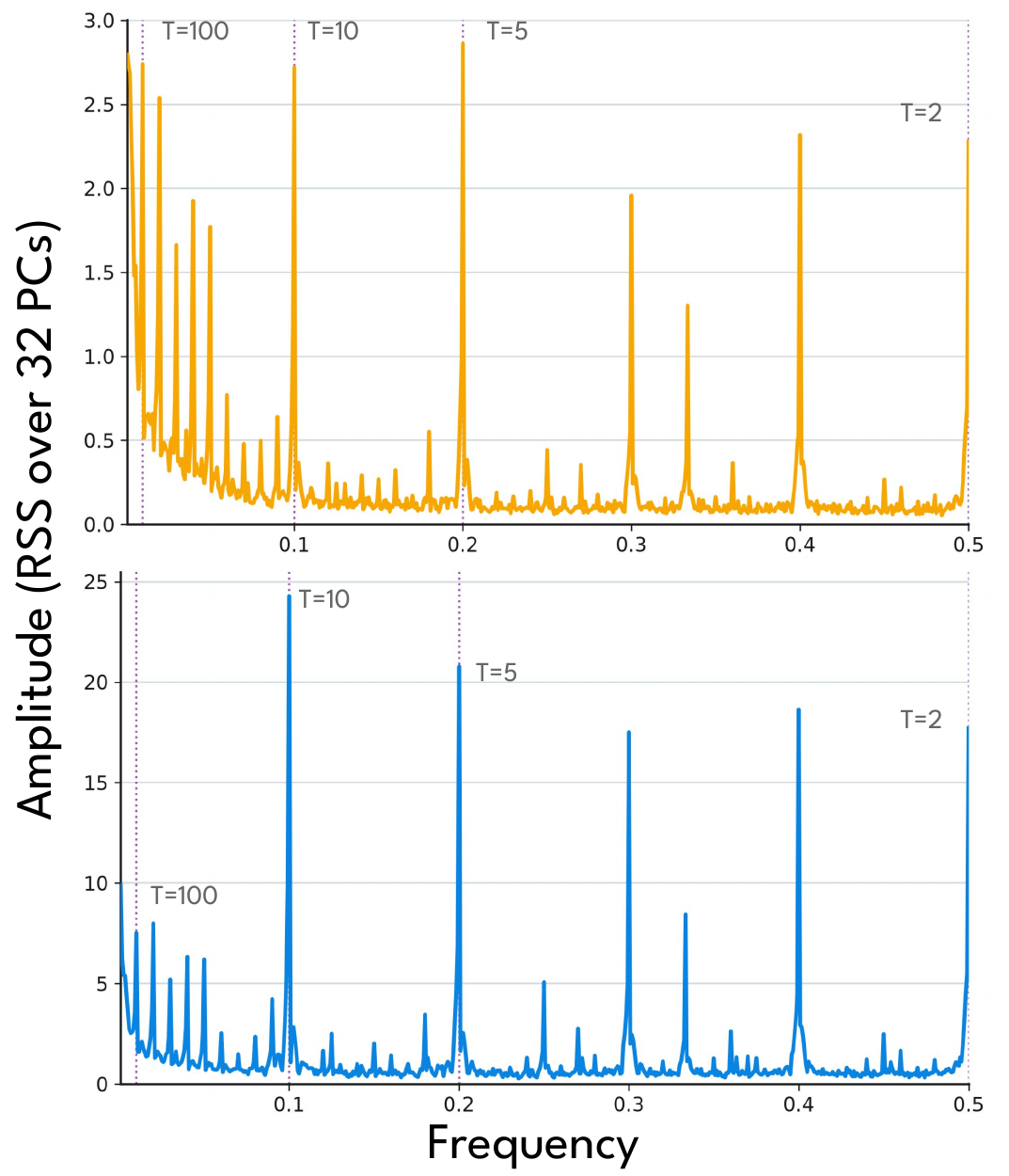}
       
        \label{fig:periodicity}
    \end{subfigure}
    \hfill
    \begin{subfigure}[b]{0.40\linewidth}
        \centering
        \includegraphics[width=\linewidth]{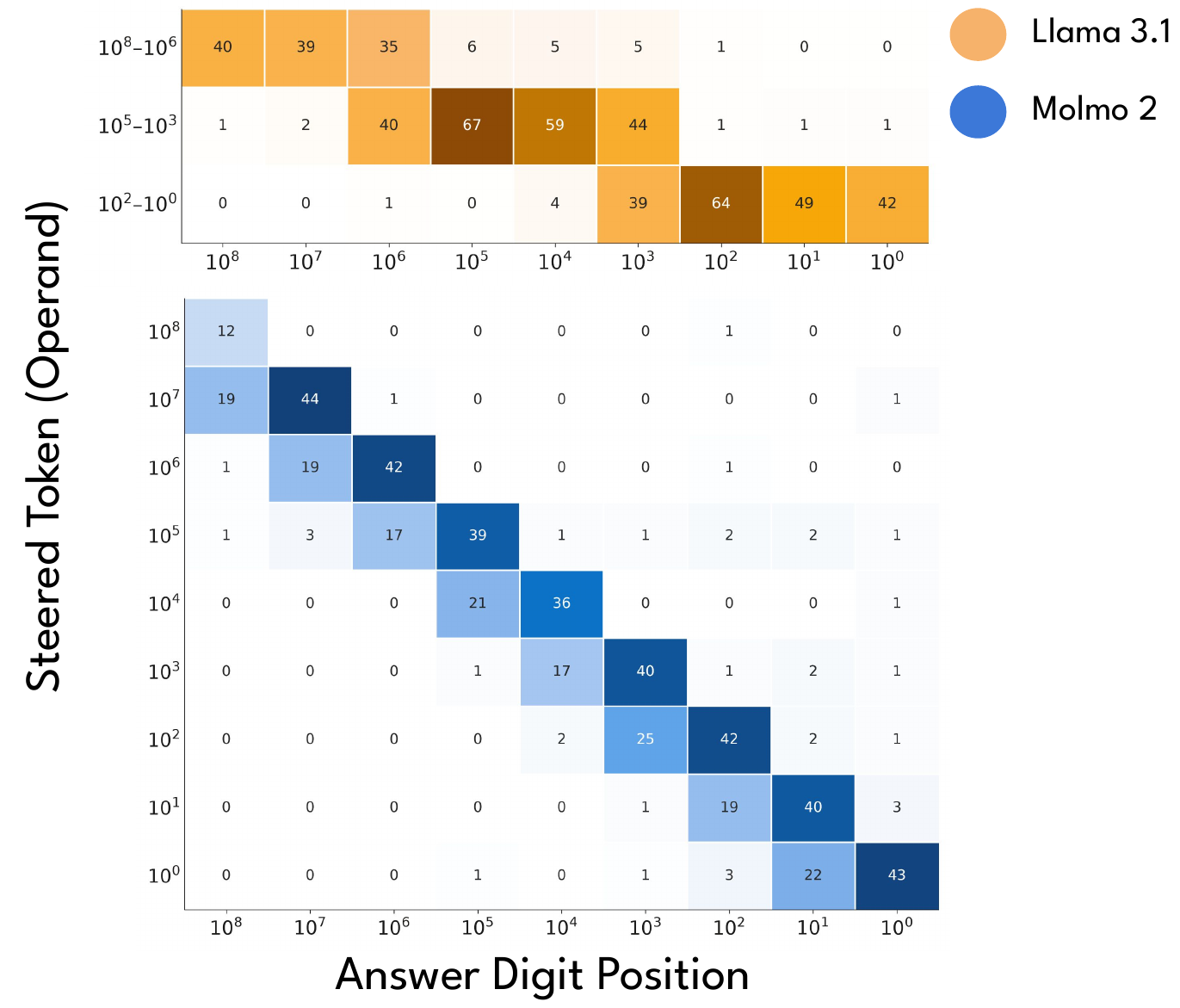}
        
        \label{fig:causal-steering}
    \end{subfigure}

    \caption{\textbf{Properties of Number Representation.}
    \figno{\textit{(Left)}} \textbf{Linearity \& Monotonicity.} The PC1 score changes linearly with the number and the structure is contiguous, making it monotonic.   \figno{\textit{(Mid)}}  \textbf{Periodicity.} Fourier decomposition reveals periodic structure in the numerical representations.
    \figno{\textit{(Right)}} \textbf{Steerability.}
    Multi-digit and single-digit tokenizer models can change only the digits corresponding to the steered token, and one token to the left because of carry-over. This suggests that the steering vector varies with the place, which says there exists a different structure for each place.}
    \label{fig:number_representation}
\end{figure}

% \begin{figure}[t]
%     \centering
%     \includegraphics[width=0.45\linewidth]{Figures/steeroperandvsanswer.pdf}
%     \caption{\textbf{Steerability with input vs.\ output.} We compute the \% change in the output answer when we steer the operand (input) and when we steer the answer (output). Earlier layers show steerability with input and later layers with output.}
%     \label{fig:steeroperand}
% \end{figure}

\begin{figure}[t]
    \centering
    \begin{subfigure}[b]{0.45\linewidth}
        \centering
        \includegraphics[width=\linewidth]{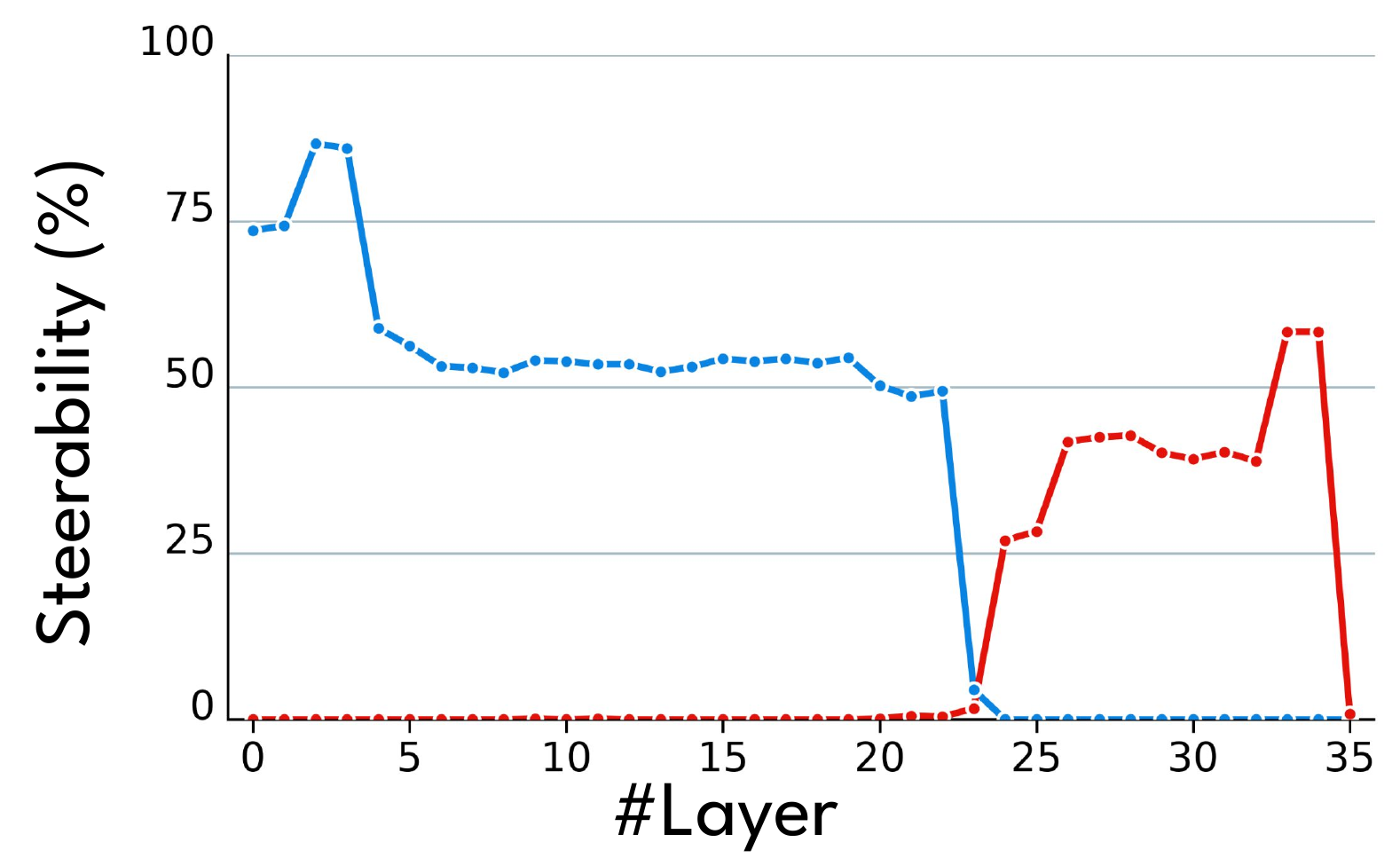}
    \end{subfigure}
    \hfill
    \begin{subfigure}[b]{0.45\linewidth}
        \centering
        \includegraphics[width=\linewidth]{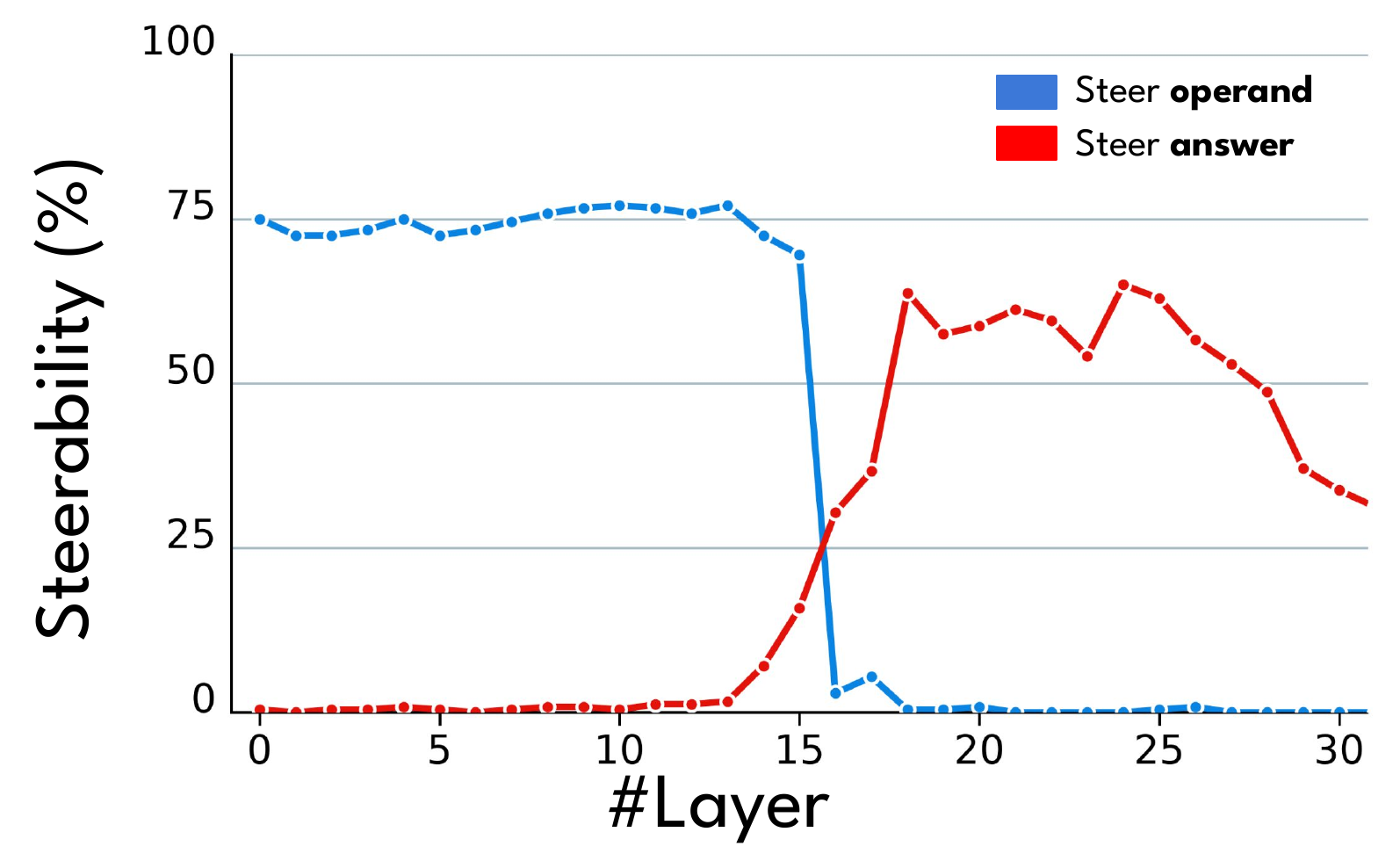}
    \end{subfigure}

    \caption{\textbf{Layer-wise Steerability of Input and Output Representations.} We compute the \% change in the output answer when we steer the operand (input) and when we steer the answer (output). Earlier layers show steerability with input and later layers with output. Here \figno{(\textit{Left})} is for Molmo2 and \figno{\textit{(Right)}} is for Llama3.1.} 
    \label{fig:steeroperand}
\end{figure}

\subsection{Single-Token Number Representation}

We first study the properties of numerical representations by analyzing the input residual stream of operand $a$ in $a+b=c$.

\textbf{Monotonicity.} We apply Singular Value Decomposition (SVD) on top of the layer activations to get the major Principal Components (PC) for the token corresponding to the number. We notice that contiguous clusters are formed within the \textit{PC1--PC2} plane without any non-linear dimensionality reduction technique like t-SNE or UMAP~\citep{umap}, as shown in \figno{Fig.~\ref{fig:number_representation}} (\textit{left}). It shows that the number representations are monotonic and are approximately linearly separable along a PC1 projection measured by
\[
\mathrm{PC1_{score}}^{(l)}
=
\left(h_l - \mu_l\right)^\top v_{\mathrm{PC1}}^{(l)},
\]
where $h_l$ is the residual stream, $\mu_l$ is the sample mean, and $v_{\mathrm{PC1}}^{(l)}$ is the \textit{PC1} vector at layer $l$.

\textbf{Linearity.} In \figno{Fig.~\ref{fig:number_representation}} (\textit{left}), we can see that, as we scale the numbers, the absolute value of PC1 increases steadily, suggesting that approximate linearity exists. 

\textbf{Periodicity.} We apply Fourier decomposition of the continuous number domain over the Root-Sum-Squared (RSS) of the top 32 PCs to the frequency domain. We notice that the number periods are $T \in \{2,5,10,100\}$, as shown in \figno{Fig.~\ref{fig:number_representation}} (\textit{mid}).

Based on prior work \citep{levy2025languagemodelsencodenumbers, nanda2023grokking, zhou2024fourier, kantamneni2025languagemodelsusetrigonometry}, numerical representations have shown circular structures with sinusoidal components (e.g., the clock algorithm). Our observations of monotonicity, linearity, and periodicity in single-token number representations suggest a helical basis that combines a linear component encoding magnitude and a sinusoidal component encoding periodicity. We define the helical basis for a number $y$ as:

\begin{equation}\label{eq:helix_single}
  \boldsymbol{\varphi}(y)
  = \Bigl[y,\;
  \cos\tfrac{2\pi y}{T},\;
  \sin\tfrac{2\pi y}{T}
  \,\Bigr]_{T \in \mathcal{T}},
  \quad
  \mathcal{T} = \{T_0  \mid T_0 \in \{2,5,10,100\}\},
\end{equation}
where \[y \in
\begin{cases}
\{0,\ldots,9\}, & \text{single-digit tokenizer},\\
\{0,\ldots,999\}, & \text{multi-digit tokenizer}.
\end{cases}
\]

All prior works base their analysis on having unique embeddings for numbers; we now check how the representation looks when numbers are split into multiple tokens, i.e., $y>9$ for single-digit and $y>999$ for multi-digit tokenizers.

\subsection{Multi-Token Number Representation}

For multi-token numbers, the value of the number is spread across positions, which raises questions such as: does each token hold only its own digits? Does the model combine the tokens into one quantity? A linear probe cannot answer this, because it only shows that a token's residual \textit{correlates} with its digits, but cannot answer whether the model \textit{uses} them. So we intervene directly. In the task of 9-digit operand addition $a+b=c$, we steer operand $a$ in the initial layers as suggested in \figno{Fig.~\ref{fig:steeroperand}} and check which digits of the output change.

\paragraph{Causal Steering over Linear Probing.}

At token $k$ and layer $l$, we fit a ridge probe from the residual $h_k$ to
that token's own digit(s), take its unit direction $w$, and steer,
\begin{equation}
  h_k \leftarrow h_k + \alpha\,\sigma\,w ,
  \label{eq:alpha-push}
\end{equation}
where $\sigma$ is the standard deviation of the data projected onto $w$, so the scalar
$\alpha$ is measured in units of the model's own spread. The embedding of the last token contains the entire number, which can be validated with linear probing, as discussed in \citep{aclpaper}. Yet causal interventions on that last token do not alter other places, as shown in \figno{Fig.~\ref{fig:number_representation}} (\textit{right}) and \figno{Tab.~\ref{tab:probe_vs_steer}}. This suggests correlation does not imply causation.

% preamble: \usepackage{float}, \usepackage[table]{xcolor}, booktabs, graphicx, multirow
\definecolor{hgray}{HTML}{ECEEF1}
\definecolor{hblue}{HTML}{0A84E3}
\definecolor{horange}{HTML}{F8A600}
\begin{table}[H]
\centering
\setlength{\tabcolsep}{4pt}
\renewcommand{\arraystretch}{1.1}
\setlength{\aboverulesep}{0pt}\setlength{\belowrulesep}{0pt}
\resizebox{0.8\linewidth}{!}{%
\begin{tabular}{ll|ccccccccc}
\toprule
\rowcolor{hgray}
\textbf{Model} & \textbf{Digit place} $\rightarrow$ & $10^{8}$ & $10^{7}$ & $10^{6}$ & $10^{5}$ & $10^{4}$ & $10^{3}$ & $10^{2}$ & $10^{1}$ & $10^{0}$ \\
\midrule
\multirow{2}{*}{Molmo2-8B} & Probe acc. (\%) & \cellcolor{hblue!90}100.0 & \cellcolor{hblue!90}99.7 & \cellcolor{hblue!90}100.0 & \cellcolor{hblue!90}100.0 & \cellcolor{hblue!90}99.8 & \cellcolor{hblue!90}100.0 & \cellcolor{hblue!90}100.0 & \cellcolor{hblue!90}100.0 & \cellcolor{hblue!90}\textbf{100.0} \\
 & Steerability (\%) & 0.0 & 0.0 & 0.0 & 0.7 & 0.0 & 0.7 & 3.4 & \cellcolor{hblue!8}22.1 & \cellcolor{hblue!23}\textbf{43.0} \\
\midrule
\multirow{2}{*}{Llama-3.1-8B} & Probe acc. (\%) & \cellcolor{horange!80}92.9 & \cellcolor{horange!56}74.6 & \cellcolor{horange!72}86.7 & \cellcolor{horange!79}92.1 & \cellcolor{horange!73}88.1 & \cellcolor{horange!90}100.0 & \cellcolor{horange!90}\textbf{99.7} & \cellcolor{horange!90}\textbf{100.0} & \cellcolor{horange!90}\textbf{99.9} \\
 & Steerability (\%) & 0.0 & 0.0 & 0.8 & 0.4 & 3.8 & \cellcolor{horange!20}39.2 & \cellcolor{horange!44}\textbf{63.8} & \cellcolor{horange!29}\textbf{48.8} & \cellcolor{horange!23}\textbf{42.5} \\
\bottomrule
\end{tabular}}
\caption{\textbf{Correlation Does Not Imply Causation.} Although information is decodable across all places from the last token of operand $a$, causal steering only affects its corresponding digit places in the answer. This motivates our study of analyzing individual token representations rather than the last token.}
\label{tab:probe_vs_steer}
\end{table}

\begin{figure}[t]
  \centering
  \includegraphics[width=\linewidth]{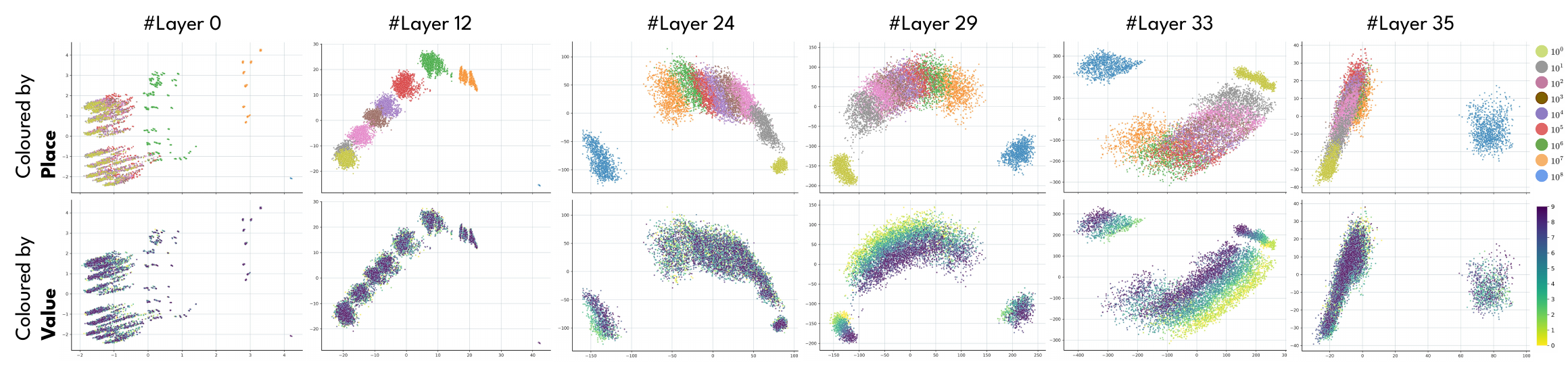}
  \caption{\textbf{Clustering of Place and Value.} The place is encoded in distinctive clusters much earlier compared to value, suggesting a different representation per place. The value formation within each place cluster suggests the formation of number representation structure. Analyzed on the answer tokens of Molmo2. More details in \textit{Supplementary}.}
  \label{fig:multi_token}
\end{figure}

\textbf{Occurrence of Place and Value structure.} Each place now holds a different ridge vector for causal steering, showing a different structure for each place. We analyzed output $c$ on the major PC plane across layers in \figno{Fig.~\ref{fig:multi_token}}; it shows that clustering for place occurs much earlier in the model and stays clustered throughout, while the value cluster is formed much later. This remains our main motive for a fit which is indexed based on place, as early formation of place-specific clusters suggests that each token position develops a distinct representational structure. Within this structure, the value exhibits a monotonic or near monotonic trend, which suggests that the fit will become causally relevant only in the later layers, through formation of the helical structure. Importantly, within each place cluster, the variance $\rho_L$ stays near $0.39$ up to \textit{layer~22}, then doubles to $0.78$ by \textit{layer~30}. This increase in variance indicates that the structure progressively expands as the representations propagate to deeper layers. More details are provided in the \textit{Supplementary Material}.

\subsection{Numerical Structure is Modality Agnostic}

To understand the numeric structure for VLM when we provide input as images, we render a single number in an image and ask the model to read it. Molmo2 reads 9-digit numbers (\textit{$99.6\%$} accuracy) but Idefics3 cannot (\textit{$0\%$}), so it reads 3-digit numbers (\textit{$96\%$}). \figno{Tab.~\ref{tab:image_grid}} shows that the DAS subspace trained on \emph{text} fits the image representation almost equally well without retraining (Molmo2 - \textit{$0.48$} vs.\ \textit{$0.50$} and Idefics3 - \textit{$0.30$} vs.\ \textit{$0.29$}), indicating that numbers read from images share the representation used for text.

\definecolor{hgray}{HTML}{ECEEF1}
\definecolor{hblue}{HTML}{0A84E3}
\definecolor{horange}{HTML}{F8A600}
\begin{table*}[t]
\centering
\setlength{\tabcolsep}{2.5pt}
\renewcommand{\arraystretch}{1.15}
\setlength{\aboverulesep}{0pt}\setlength{\belowrulesep}{0pt}
\resizebox{\textwidth}{!}{%
\begin{tabular}{cc|ccccccccc|ccccccccc!{\vrule width 1.2pt}c|c}
\toprule
\rowcolor{hgray}
\multicolumn{2}{l|}{} & \multicolumn{18}{c!{\vrule width 1.2pt}}{\large\textbf{Molmo2-8B (L34) (9-digit number)}} & \multicolumn{2}{c}{\large\textbf{Idefics3-8B (L20), (3-digit number)}} \\
% added: blue rule under Molmo2, orange under Idefics3, grey under the Token/Fit columns (needs \usepackage{hhline})
\noalign{\global\arrayrulewidth=1.2pt}\hhline{>{\arrayrulecolor{hgray}}--|>{\arrayrulecolor{hblue}}------------------>{\arrayrulecolor{horange}}--}\noalign{\global\arrayrulewidth=0.4pt}\arrayrulecolor{black}
\rowcolor{hgray}
\multicolumn{2}{l|}{\Large\textbf{Token} $\rightarrow$} & \multicolumn{9}{c|}{\textbf{Image Trained DAS-20}} & \multicolumn{9}{c!{\vrule width 1.2pt}}{\textbf{Text Trained DAS-20 (transfer)}} & \multicolumn{1}{c|}{\textbf{Image Trained DAS-20}} & \multicolumn{1}{c}{\textbf{Text Trained DAS-20 (Transfer)}} \\
\rowcolor{hgray}
\multicolumn{2}{l|}{\Large\textbf{Fit} $\downarrow$} & \large\textbf{$10^{8}$} & \large\textbf{$10^{7}$} & \large\textbf{$10^{6}$} & \large\textbf{$10^{5}$} & \large\textbf{$10^{4}$} & \large\textbf{$10^{3}$} & \large\textbf{$10^{2}$} & \large\textbf{$10^{1}$} & \large\textbf{$10^{0}$} & \large\textbf{$10^{8}$} & \large\textbf{$10^{7}$} & \large\textbf{$10^{6}$} & \large\textbf{$10^{5}$} & \large\textbf{$10^{4}$} & \large\textbf{$10^{3}$} & \large\textbf{$10^{2}$} & \large\textbf{$10^{1}$} & \large\textbf{$10^{0}$} & \large\textbf{$10^{2}$--$10^{0}$} & \large\textbf{$10^{2}$--$10^{0}$} \\
\midrule
\multirow{9}{*}{\rotatebox[origin=c]{90}{\large\textbf{Place-Scaled Helix}}} & $10^{8}$ & \cellcolor{hblue!90}\textbf{.77} & \cellcolor{hblue!1}.05 & -.01 & -.01 & .00 & -.01 & -.01 & -.01 & -.01 & \cellcolor{hblue!79}\textbf{.71} & .03 & -.01 & -.01 & .00 & -.01 & -.01 & -.01 & -.01 & -- & -- \\
 & $10^{7}$ & \cellcolor{hblue!38}.46 & \cellcolor{hblue!41}\textbf{.48} & .00 & -.01 & -.01 & -.01 & -.01 & -.01 & -.01 & \cellcolor{hblue!21}.32 & \cellcolor{hblue!36}\textbf{.45} & -.01 & -.01 & -.01 & -.01 & -.01 & -.01 & -.01 & -- & -- \\
 & $10^{6}$ & \cellcolor{hblue!8}.18 & \cellcolor{hblue!9}.20 & \cellcolor{hblue!38}\textbf{.46} & -.01 & -.01 & -.01 & -.01 & -.01 & -.01 & \cellcolor{hblue!3}.11 & \cellcolor{hblue!7}.17 & \cellcolor{hblue!35}\textbf{.44} & -.01 & -.01 & -.01 & -.01 & -.02 & -.01 & -- & -- \\
 & $10^{5}$ & \cellcolor{hblue!8}.19 & .00 & \cellcolor{hblue!9}.20 & \cellcolor{hblue!36}\textbf{.44} & .00 & -.01 & -.01 & -.01 & -.01 & \cellcolor{hblue!3}.11 & -.01 & \cellcolor{hblue!7}.17 & \cellcolor{hblue!31}\textbf{.41} & -.01 & -.01 & -.01 & -.01 & -.01 & -- & -- \\
 & $10^{4}$ & \cellcolor{hblue!8}.19 & .00 & -.01 & \cellcolor{hblue!9}.20 & \cellcolor{hblue!37}\textbf{.46} & .00 & -.01 & -.01 & -.01 & \cellcolor{hblue!3}.11 & -.01 & -.01 & \cellcolor{hblue!7}.16 & \cellcolor{hblue!33}\textbf{.42} & -.01 & -.01 & -.01 & -.01 & -- & -- \\
 & $10^{3}$ & \cellcolor{hblue!8}.18 & -.01 & -.01 & .00 & \cellcolor{hblue!9}.20 & \cellcolor{hblue!36}\textbf{.45} & -.01 & -.01 & -.01 & \cellcolor{hblue!3}.11 & -.01 & -.02 & -.01 & \cellcolor{hblue!7}.17 & \cellcolor{hblue!33}\textbf{.42} & -.01 & -.01 & -.01 & -- & -- \\
 & $10^{2}$ & \cellcolor{hblue!8}.18 & -.01 & -.01 & -.01 & .00 & \cellcolor{hblue!8}.19 & \cellcolor{hblue!38}\textbf{.46} & -.01 & -.01 & \cellcolor{hblue!3}.10 & -.01 & -.01 & -.01 & -.01 & \cellcolor{hblue!7}.16 & \cellcolor{hblue!33}\textbf{.43} & -.01 & -.01 & \cellcolor{horange!72}\textbf{.28} & \cellcolor{horange!82}\textbf{.30} \\
 & $10^{1}$ & \cellcolor{hblue!8}.19 & -.01 & -.02 & -.01 & -.01 & -.01 & \cellcolor{hblue!9}.19 & \cellcolor{hblue!40}\textbf{.47} & -.01 & \cellcolor{hblue!3}.11 & -.01 & -.02 & -.01 & -.01 & -.01 & \cellcolor{hblue!6}.16 & \cellcolor{hblue!35}\textbf{.44} & -.01 & \cellcolor{horange!79}\textbf{.30} & \cellcolor{horange!90}\textbf{.32} \\
 & $10^{0}$ & \cellcolor{hblue!8}.19 & .00 & -.01 & -.01 & -.01 & -.01 & -.01 & \cellcolor{hblue!9}.20 & \cellcolor{hblue!51}\textbf{.55} & \cellcolor{hblue!3}.11 & -.01 & -.01 & -.01 & -.01 & -.01 & -.01 & \cellcolor{hblue!7}.16 & \cellcolor{hblue!52}\textbf{.56} & \cellcolor{horange!79}\textbf{.30} & \cellcolor{horange!80}\textbf{.30} \\
\cmidrule(l{2pt}){1-22}
\multirow{5}{*}{\rotatebox[origin=c]{90}{\large\textbf{Other Fits}}}
 & place-scaled circle & \cellcolor{hblue!36}.45 & \cellcolor{hblue!10}.21 & \cellcolor{hblue!9}.19 & \cellcolor{hblue!8}.18 & \cellcolor{hblue!8}.19 & \cellcolor{hblue!8}.18 & \cellcolor{hblue!8}.19 & \cellcolor{hblue!9}.19 & \cellcolor{hblue!11}.22 & \cellcolor{hblue!21}.32 & \cellcolor{hblue!7}.17 & \cellcolor{hblue!7}.17 & \cellcolor{hblue!6}.15 & \cellcolor{hblue!6}.16 & \cellcolor{hblue!6}.16 & \cellcolor{hblue!6}.16 & \cellcolor{hblue!7}.16 & \cellcolor{hblue!10}.21 & \cellcolor{horange!18}.12 & \cellcolor{horange!17}.12 \\
 & normal helix & \cellcolor{hblue!8}.19 & .00 & -.01 & -.01 & -.01 & -.01 & -.01 & \cellcolor{hblue!9}.20 & \cellcolor{hblue!51}.55 & \cellcolor{hblue!3}.11 & -.01 & -.01 & -.01 & -.01 & -.01 & -.01 & \cellcolor{hblue!7}.16 & \cellcolor{hblue!52}.56 & \cellcolor{horange!79}.30 & \cellcolor{horange!80}.30 \\
 & circle & \cellcolor{hblue!9}.19 & .00 & .00 & -.01 & -.01 & -.01 & .00 & .00 & \cellcolor{hblue!11}.22 & \cellcolor{hblue!4}.12 & .00 & .00 & -.01 & -.01 & -.01 & -.01 & .00 & \cellcolor{hblue!10}.21 & \cellcolor{horange!18}.12 & \cellcolor{horange!17}.12 \\
 & log($y$) & \cellcolor{hblue!14}.26 & .02 & .00 & .00 & .00 & .00 & .00 & .00 & .00 & \cellcolor{hblue!5}.14 & .01 & .00 & .00 & .00 & .00 & .00 & .00 & .00 & \cellcolor{horange!3}.05 & \cellcolor{horange!3}.04 \\
 & linear($y$) & \cellcolor{hblue!9}.19 & .01 & .00 & .00 & .00 & .00 & .00 & .00 & .00 & \cellcolor{hblue!4}.12 & .00 & .00 & .00 & .00 & .00 & .00 & .00 & .00 & \cellcolor{horange!4}.05 & \cellcolor{horange!3}.04 \\
\bottomrule
\end{tabular}}
\caption{\textbf{$R^2$ for Number Representation Derived from Image}.  Molmo2 reads a 9-digit number (one token per digit) and Idefics3, which cannot read 9-digit numbers from an image, reads a 3-digit one (one token). \figno{(\textit{Image Trained DAS})} For each answer token we train a 20-dim DAS subspace on this image task and fit the token's image activations inside it. It shows $R^2$ is maximum for Place-Scaled helix following the text only structure. \figno{(\textit{Text Trained DAS})} The same image activations fitted inside the 20-dim DAS subspace trained on text addition, with no retraining. The fit is almost unchanged (Molmo2 -  0.48 vs 0.50; Idefics3 - 0.30 vs 0.29), so the number read from an image lives in the subspace learned from text.}
\label{tab:image_grid}
\end{table*}

\section{Place-Scaled Helix Structure}
\label{sec:place-scaled helix}
Single-token numbers in LLMs are represented as a normal helix, which has a linear component encoding magnitude combined with sinusoidal components at periods $T \in \{2,5,10,100\}$~\citep{kantamneni2025languagemodelsusetrigonometry}. But it fails to generalize for multi-token numbers \figno{Tab. \ref{tab:cross_place_grid_single}}. We further identified three constraints a multi-token numeric structure must satisfy: 

\circlednum{1} Each token should have linearity and periodicity (helix form); 
\circlednum{2} The basis must be indexed by place, since each place holds different structure;
\circlednum{3} Expansion of structure with place, suggested by increase in variance per cluster in \figno{Fig.~\ref{fig:multi_token}}.

% The minimal basis satisfying all three is a helix whose periods scale with place as represented in \figno{Fig. \ref{fig:teaser}}. For a number $y$ at site $p$:
% \begin{equation}\label{eq:basis}
%   \boldsymbol{\varphi}_p(y)
%   = \Bigl[\,y,\;
%   \cos\tfrac{2\pi y}{T},\;
%   \sin\tfrac{2\pi y}{T}
%   \,\Bigr]_{T \in \mathcal{T}_p},
%   \quad
%   \mathcal{T}_p = \{T_0 \cdot 10^{p} \mid T_0 \in \{2,5,10,100\}\}.
% \end{equation}

 % For $n$ samples the design matrix $\boldsymbol{\Phi}_p \in \mathbb{R}^{n \times m}$ stacks $\boldsymbol{\varphi}_p(y_i)^\top$ row-wise, with $m = 2|T|+1$. We validate this choice against the unscaled helix ~\citep{kantamneni2025languagemodelsusetrigonometry}, circle, logarithmic, linear and find that each site's representation is best described by the place-scaled helix when scaled by $10^p$ as shown in \figno{Fig. \ref{fig:patch}}\textit{(left)}.

The minimal basis satisfying all three is a helix whose periods scale with place as represented in \figno{Fig.~\ref{fig:teaser}}. For a number $y$ at site $p$:
\begin{equation}\label{eq:basis}
  \boldsymbol{\varphi}_p(y)
  = \Bigl[\,y,\;
  \cos\tfrac{2\pi y}{T},\;
  \sin\tfrac{2\pi y}{T}
  \,\Bigr]_{T \in \mathcal{T}_p},
  \quad
  \mathcal{T}_p = \{T_0 \cdot 10^{\gamma p} \mid T_0 \in \{2,5,10,100\}\},
\end{equation}
where $\gamma=1$ for single-digit tokenizers and $\gamma=3$ for multi-digit tokenizers, since at place $p$, a multi-digit token spans three orders of magnitude as it represents $[0, 999]$ in one token.

For $n$ samples, the design matrix $\boldsymbol{\Phi}_p \in \mathbb{R}^{n \times m}$ stacks $\boldsymbol{\varphi}_p(y_i)^\top$ row-wise, with $m = 2|\mathcal{T}_p|+1$. We validate this choice against the unscaled helix~\citep{kantamneni2025languagemodelsusetrigonometry}, circle, logarithmic, and linear fits, and find that each site's representation is best described by the place-scaled helix when scaled by $10$ as shown in \figno{Fig.~\ref{fig:helix_subspace}} \textit{(left)}.

% \subsection{Evaluation of Numeric Structure using Aligned Subspace}

% The residual stream at layer $\ell$, $\mathbf{h}^{\ell} \in \mathbb{R}^d$, carries the variance in the input prompt, which includes text, operations, and other modalities (i.e., images), not only the numbers. Fitting the helix directly in $\mathbb{R}^d$ would lead to improper formulation of numeric structure with these other sources of variance. We therefore first isolate a low-dimensional subspace that captures numeric content specifically.

\section{Evaluation of Numeric Structure using Aligned Subspace}
\label{sec:Numeric-structure-using-aligned-subspace}

The residual stream at layer $\ell$, $\mathbf{h}^{\ell} \in \mathbb{R}^d$, carries the variance in the input prompt, which includes text, operations, and other modalities (i.e., images), not only the numbers. Fitting the helix directly in $\mathbb{R}^d$ would lead to improper formulation of numeric structure with these other sources of variance. We therefore first isolate a low-dimensional subspace that captures numeric content specifically.

\begin{figure}[t]
    \centering

    % First subfigure
    \begin{subfigure}[b]{0.35\linewidth}
        \centering
        \includegraphics[width=\linewidth]{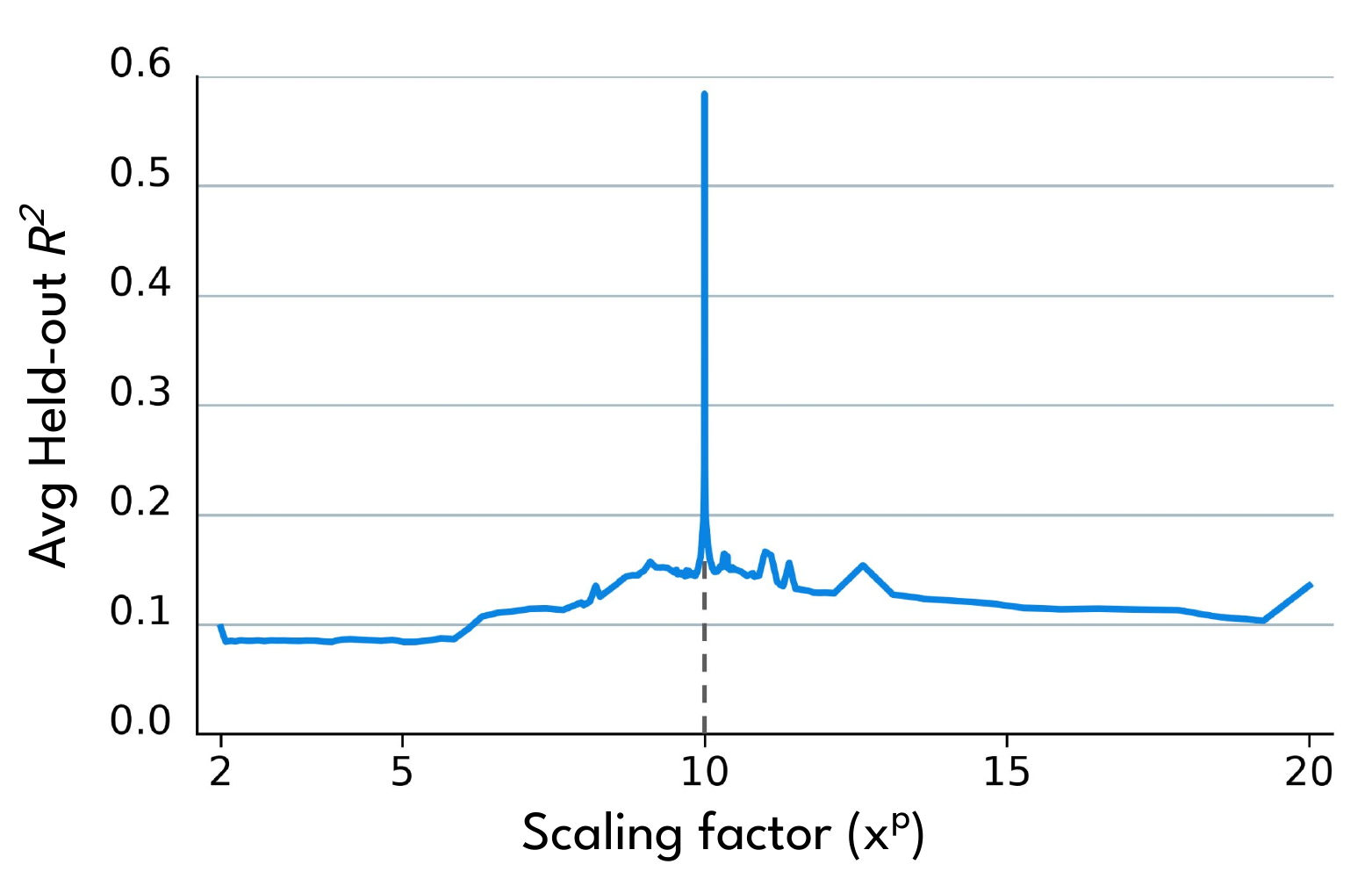}
        \label{fig:scaling}
    \end{subfigure}
    \hfill
    % Second subfigure
    \begin{subfigure}[b]{0.29\linewidth}
        \centering
        \includegraphics[width=\linewidth]{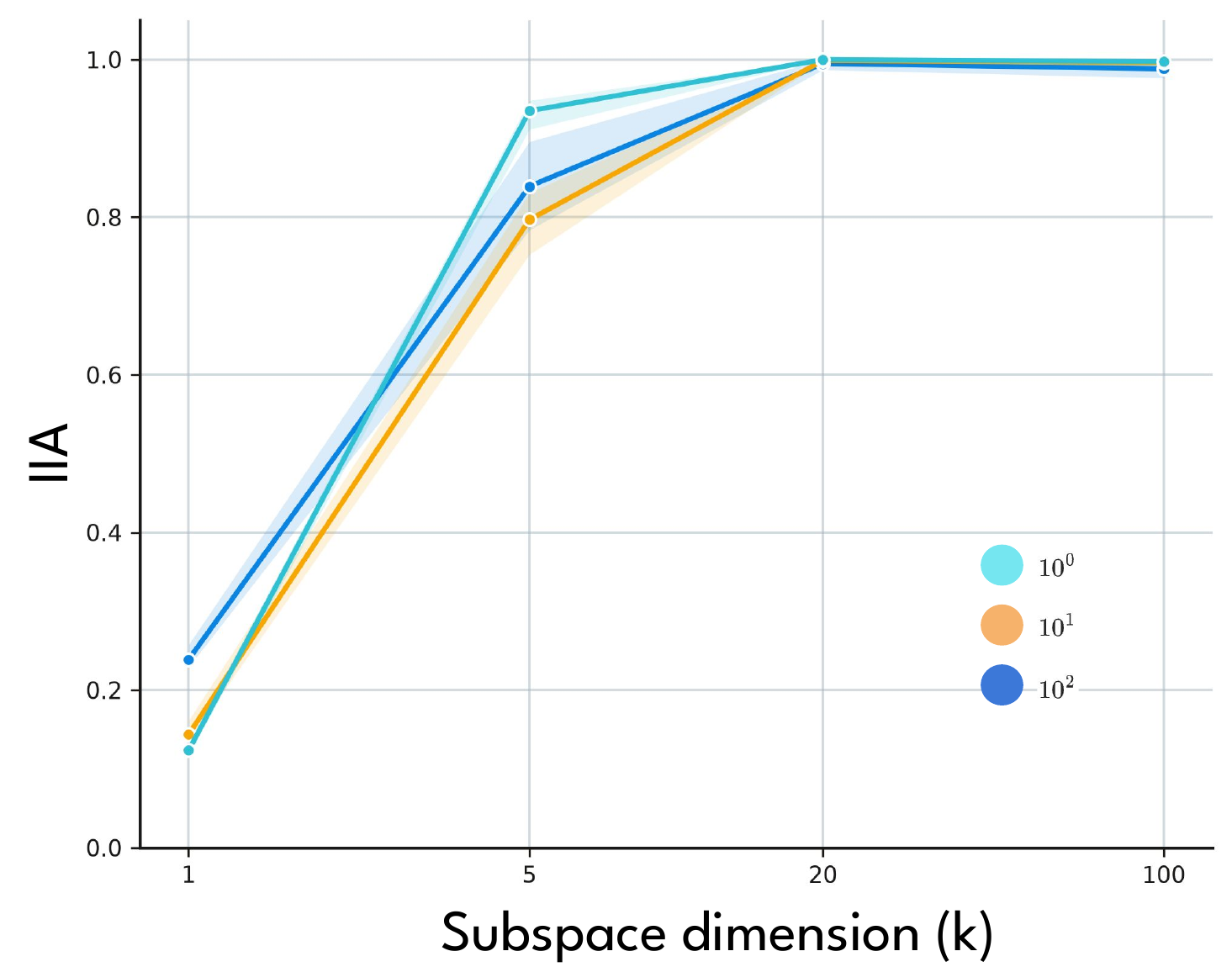}
        \label{fig:subspace_k}
    \end{subfigure}
    \hfill
    % Third subfigure
    \begin{subfigure}[b]{0.29\linewidth}
        \centering
        \includegraphics[width=\linewidth]{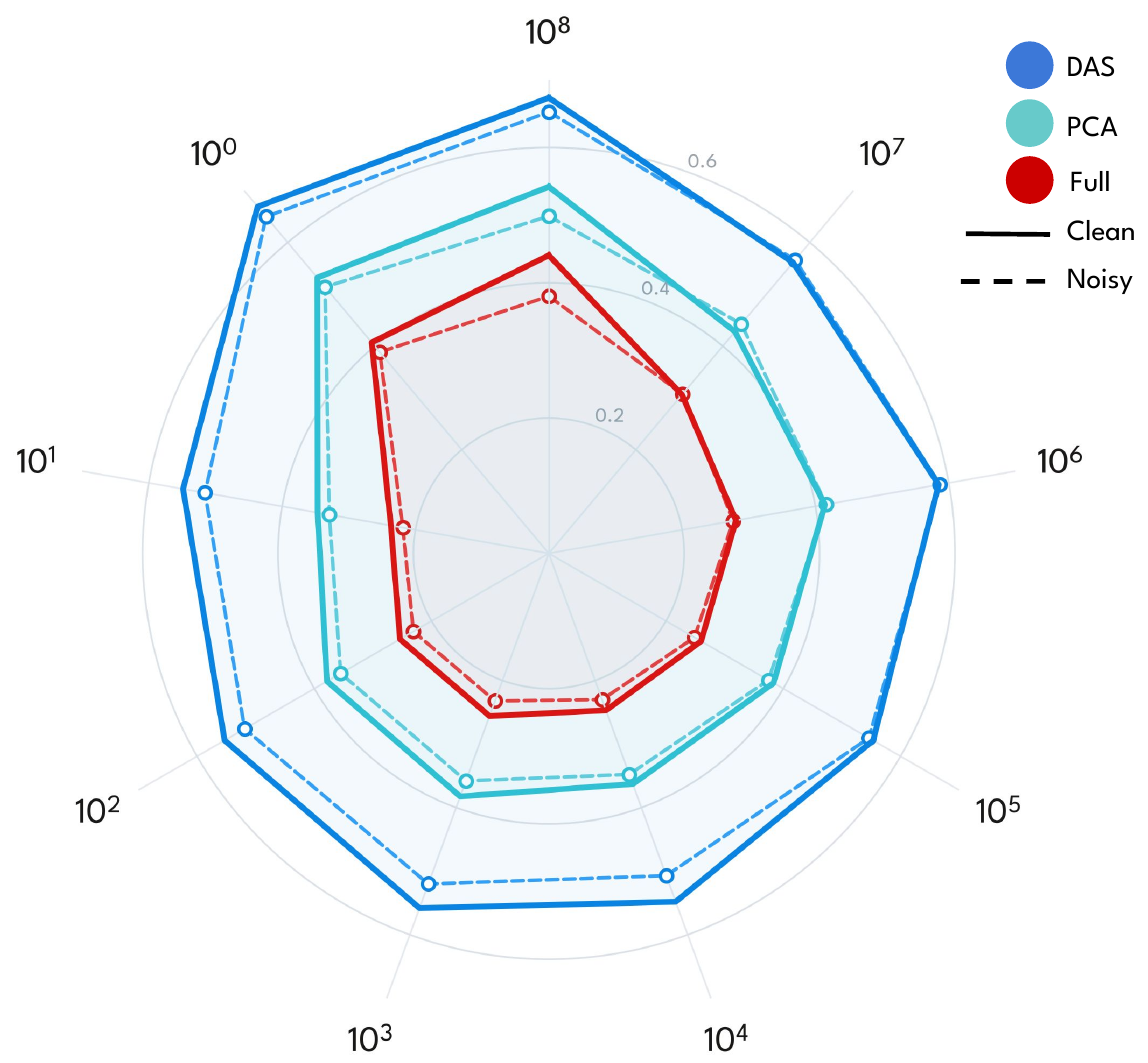}
        \label{fig:dasvsfull}
    \end{subfigure}

    \caption{
    \figno{\textit{(Left)}} \textbf{Scaling Factor in Place-Scaled Helix.} The base $10^p$ achieves the highest $R^2$ when averaged across all token positions, potentially reflecting the model's base-10 numerical structure. 
    \figno{\textit{(Mid)}} \textbf{Finding Numeric Subspace.} The $k=20$ trained orthonormal vectors are sufficient to represent any number, achieving 100\% intervention accuracy.
    \figno{\textit{(Right)}} \textbf{Superiority of Aligned Subspace.} The $R^2$ is highest with the $k=20$ subspace trained through DAS, exceeding the fit obtained using the full 4096-dimensional space. Tested on 9-token number representations on noisy data.}
    \label{fig:helix_subspace}
\end{figure}

Using Distributed Alignment Search (DAS)~\citep{das}, we learn $k$ orthonormal directions $\mathbf{R}^{\ell} \in \mathbb{R}^{d \times k}$ for each layer and answer position token pair, giving the projected code $\mathbf{c}^{\ell} = \mathbf{R}^{\ell\top}\mathbf{h}^{\ell} \in \mathbb{R}^k$. We then fit the place-scaled basis within this subspace via ridge regression:
\begin{equation}\label{eq:ridge}
  \mathbf{W}^{*}
  = \bigl(\boldsymbol{\Phi}_p^\top \boldsymbol{\Phi}_p + \lambda\mathbf{I}\bigr)^{-1}\boldsymbol{\Phi}_p^\top\mathbf{C},
\end{equation}
\begin{wrapfigure}{r}{0.4\linewidth}
    \centering
    \includegraphics[width=\linewidth]{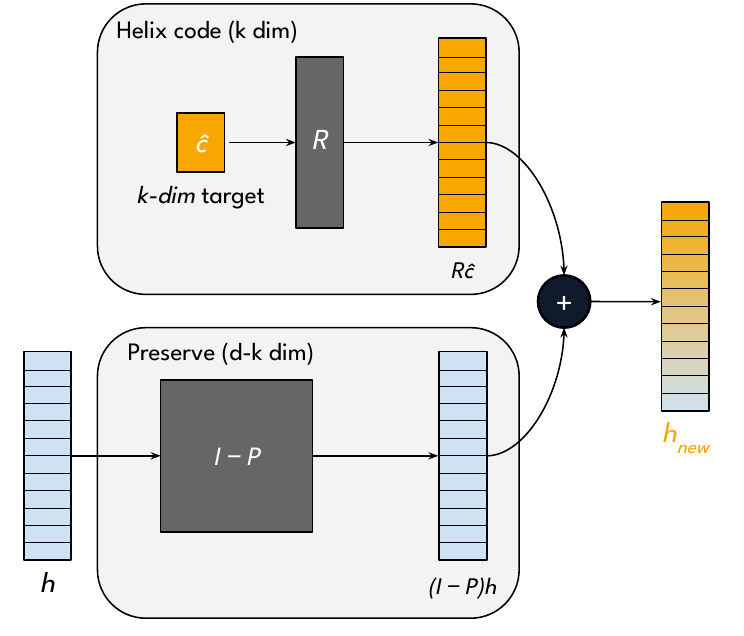}
    \caption{\textbf{$k$-dim Activation Patching.} We patch only the number-aligned $k$-dim, which contains the numeric representation from a fit to check for downstream causal intervention accuracy.}
    \label{fig:patch}
\end{wrapfigure} 
where $\mathbf{C} \in \mathbb{R}^{n \times k}$ stacks the projected codes. Fit quality is measured by the mean coefficient of determination $\bar{R}^2 = \frac{1}{k}\sum_j R_j^2$ under 5-fold cross-validation. To confirm that the model uses this subspace, we perform activation
patching~\citep{activation_patching} restricted to its $k$ dimensions. Let
$\mathbf{P} = \mathbf{R}\mathbf{R}^{\top}$ be the orthogonal projector onto the subspace spanned by the columns of $\mathbf{R} \in \mathbb{R}^{d \times k}$. Given a target number $y'$, we write the fitted code $\hat{\mathbf{c}} = \mathbf{W}^{*\top}\boldsymbol{\varphi}_p(y')$ into the subspace and leave its complement untouched:

\begin{equation}\label{eq:patch}
  \mathbf{h}_{\mathrm{new}}
  = (\mathbf{I}_d - \mathbf{P})\,\mathbf{h}
  + \mathbf{R}\,\hat{\mathbf{c}} .
\end{equation}

We patch only the $k$ numeric-aligned coordinates, and the component of $\mathbf{h}$ in the remaining $d-k$ dimensions is preserved exactly, as shown in \figno{Fig.~\ref{fig:patch}}. If $\hat{\mathbf{c}}$ is the
code the model reads, the patched forward pass should emit the digit of $y'$ at that position. We measure this as interchange intervention accuracy (IIA), which is 
the fraction of sums for which the patched output equals the digit of $y'$. Prior work~\citep{kantamneni2025languagemodelsusetrigonometry} focused on logit difference, but accuracy clearly shows the causal effect as it only measures if the output digit changes after interventions, not just the logits. 

Complete causal intervention is possible using only the \textit{20-dim} subspace of \textit{4096-dim} as shown in \figno{Fig.~\ref{fig:helix_subspace}} (\textit{mid}), which shows that we can evaluate the causal effect of the fit better in a subspace where only numbers are represented. Patching with the \textit{20-dim} aligned subspace on the \textit{4096-dim} residual stream yields a better fit than patching with the top-20 principal components or the full dimension, at every answer position on noisy data \figno{Fig.~\ref{fig:helix_subspace}} (\textit{right}). The aligned subspace maintains $R^2$ consistently above 0.5 even when the noisy set contains irrelevant text and images prior to the addition task. Addition of noisy images, still doesn't affect the numeric structure, supporting the claims of numeric structure being modality agnostic. More details in \textit{Supplementary}.

%\subsection{k-dim subspace for number representation}

%A learned orthonormal rotation $\mathbf{R} \in \mathbb{R}^{d \times d}$ (obtained via DAS) selects a $k$-dimensional number subspace, and $\mathbf{c} = \mathbf{h}\,\mathbf{R}_{:,\,1:k} \in \mathbb{R}^k$ denotes the projection of a hidden state into that subspace. The weight matrix $\mathbf{W}^{*} \in \mathbb{R}^{m \times k}$ maps from basis-function space to the number subspace and is fit by ridge regression with regularisation strength $\lambda$. The projector $\mathbf{P} = \mathbf{R}_{:,\,1:k}\,\mathbf{R}_{:,\,1:k}^\top \in \mathbb{R}^{d \times d}$ is used in causal interventions to isolate the number subspace from the remaining $d{-}k$ dimensions. We report per-dimension coefficients of determination $R^2_j$ and their mean $\bar{R}^2$ as fit quality, and interchange intervention accuracy (IIA) as the causal metric.
\section{Results}
\label{sec:General-number-representation-study}
In this section, we address three key questions: which layers matter, what constitutes a good fit for number representation, and whether the quality of the fit is causally relevant. We provide a quantitative analysis across tasks and models to systematically evaluate these questions. We analysed answer token residuals to capture the effect of task on number representation.

\begin{figure}[t]
    \centering
    \begin{subfigure}[b]{0.44\linewidth}
        \centering
        \includegraphics[width=\linewidth]{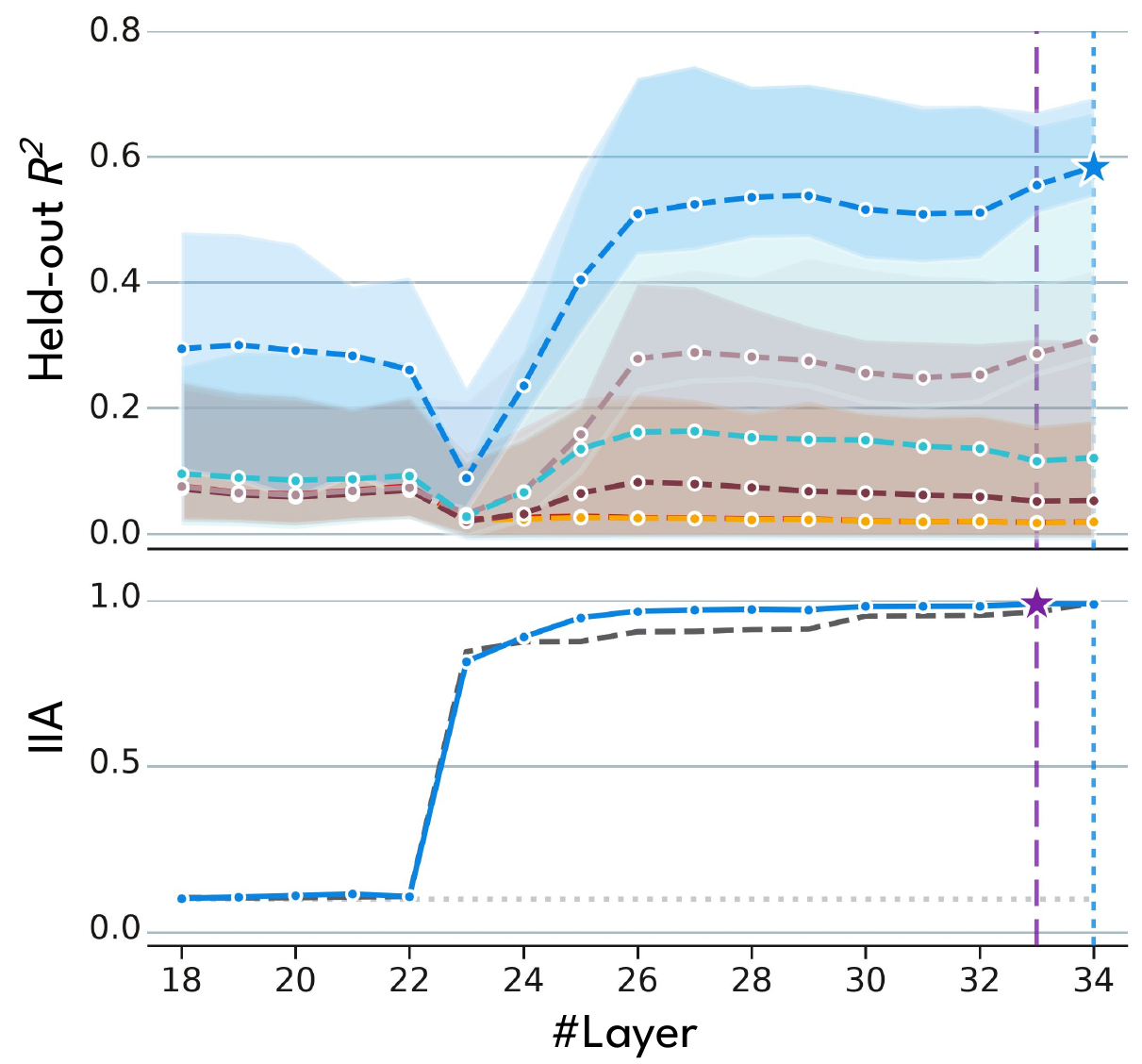}
    \end{subfigure}
    \hfill
    \begin{subfigure}[b]{0.55\linewidth}
        \centering
        \includegraphics[width=\linewidth]{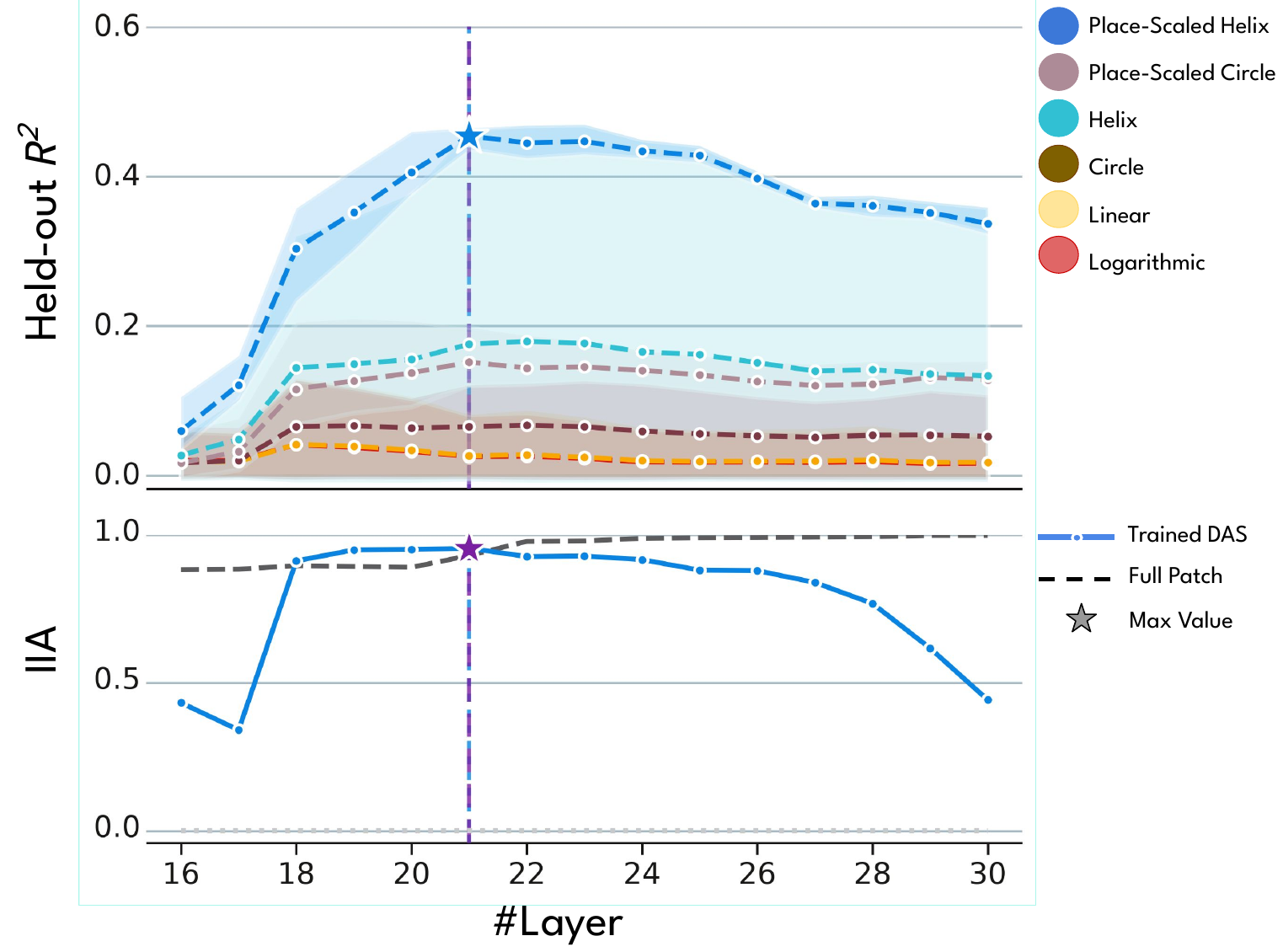}
    \end{subfigure}

    \caption{\textbf{Emergence of Causality.} Place-Scaled Helix shows better fit compared to other structures and reaches maximum for (\blue{\textit{Left}}) Molmo2 at layer 32-34 and (\blue{\textit{Right}}) Llama3.1 at layer 22-24.}
    \label{fig:layerfit}
\end{figure}

\definecolor{hgray}{HTML}{ECEEF1}
\definecolor{hblue}{HTML}{0A84E3}
\definecolor{opadd}{HTML}{06D6A0}
\definecolor{opsub}{HTML}{FFB703}
\definecolor{opmul}{HTML}{9B5DE5}
\definecolor{opdiv}{HTML}{EF476F}
\providecommand{\opicon}[3]{\tikz[baseline=-0.6ex,x=1em,y=1em,line cap=round,line width=2.6pt]{\begin{scope}[shift={(0.07,-0.07)}]\draw[#1!55!black] #2;\fill[#1!55!black] #3;\end{scope}\draw[#1] #2;\fill[#1] #3;}}
\begin{table*}[t]
\centering
\setlength{\tabcolsep}{2.5pt}
\renewcommand{\arraystretch}{1.15}
\setlength{\aboverulesep}{0pt}\setlength{\belowrulesep}{0pt}
\resizebox{\textwidth}{!}{%
\begin{tabular}{cc|ccccccccc|ccccccccc|ccccccccc|ccccccccc}
\toprule
\rowcolor{hgray}
\multicolumn{2}{l|}{\Large\textbf{Token} $\rightarrow$} & \multicolumn{9}{c|}{\rule{0pt}{1.6em}\Large\opicon{opadd}{(-.38,0)--(.38,0) (0,-.38)--(0,.38)}{}} & \multicolumn{9}{c|}{\rule{0pt}{1.6em}\Large\opicon{opsub}{(-.38,0)--(.38,0)}{}} & \multicolumn{9}{c|}{\rule{0pt}{1.6em}\Large\opicon{opmul}{(-.29,-.29)--(.29,.29) (-.29,.29)--(.29,-.29)}{}} & \multicolumn{9}{c}{\rule{0pt}{1.6em}\Large\opicon{opdiv}{(-.38,0)--(.38,0)}{(0,.35) circle (.14) (0,-.35) circle (.14)}} \\
\rowcolor{hgray}
\multicolumn{2}{l|}{\Large\textbf{Fit} $\downarrow$} & \large\textbf{$10^{8}$} & \large\textbf{$10^{7}$} & \large\textbf{$10^{6}$} & \large\textbf{$10^{5}$} & \large\textbf{$10^{4}$} & \large\textbf{$10^{3}$} & \large\textbf{$10^{2}$} & \large\textbf{$10^{1}$} & \large\textbf{$10^{0}$} & \large\textbf{$10^{8}$} & \large\textbf{$10^{7}$} & \large\textbf{$10^{6}$} & \large\textbf{$10^{5}$} & \large\textbf{$10^{4}$} & \large\textbf{$10^{3}$} & \large\textbf{$10^{2}$} & \large\textbf{$10^{1}$} & \large\textbf{$10^{0}$} & \large\textbf{$10^{8}$} & \large\textbf{$10^{7}$} & \large\textbf{$10^{6}$} & \large\textbf{$10^{5}$} & \large\textbf{$10^{4}$} & \large\textbf{$10^{3}$} & \large\textbf{$10^{2}$} & \large\textbf{$10^{1}$} & \large\textbf{$10^{0}$} & \large\textbf{$10^{8}$} & \large\textbf{$10^{7}$} & \large\textbf{$10^{6}$} & \large\textbf{$10^{5}$} & \large\textbf{$10^{4}$} & \large\textbf{$10^{3}$} & \large\textbf{$10^{2}$} & \large\textbf{$10^{1}$} & \large\textbf{$10^{0}$} \\
\midrule
\multicolumn{38}{l}{\cellcolor{hgray}\large\textbf{Molmo2-8B (L34)}} \\
\midrule
\multirow{9}{*}{\rotatebox[origin=c]{90}{\large\textbf{Place-Scaled Helix}}} & $10^{8}$ & \cellcolor{hblue!86}\textbf{.69} & .01 & -.01 & -.01 & -.01 & -.01 & -.01 & -.01 & -.01 & \cellcolor{hblue!81}\textbf{.67} & .01 & -.01 & -.01 & -.01 & -.01 & -.01 & -.01 & .00 & -- & -- & -- & -- & -- & -- & -- & -- & -- & -- & -- & -- & -- & -- & -- & -- & -- & -- \\
 & $10^{7}$ & \cellcolor{hblue!38}.43 & \cellcolor{hblue!60}\textbf{.56} & -.01 & -.01 & -.01 & -.01 & -.02 & -.01 & -.01 & \cellcolor{hblue!32}.39 & \cellcolor{hblue!64}\textbf{.59} & -.01 & -.01 & -.01 & -.01 & -.01 & -.01 & -.01 & -- & -- & -- & -- & -- & -- & -- & -- & -- & -- & -- & -- & -- & -- & -- & -- & -- & -- \\
 & $10^{6}$ & \cellcolor{hblue!9}.18 & \cellcolor{hblue!19}.29 & \cellcolor{hblue!63}\textbf{.58} & -.01 & -.01 & -.01 & -.02 & -.01 & -.02 & \cellcolor{hblue!5}.13 & \cellcolor{hblue!23}.32 & \cellcolor{hblue!64}\textbf{.58} & -.01 & -.01 & -.01 & -.02 & -.01 & -.01 & -- & -- & -- & -- & -- & -- & -- & -- & -- & -- & -- & -- & -- & -- & -- & -- & -- & -- \\
 & $10^{5}$ & \cellcolor{hblue!8}.17 & .00 & \cellcolor{hblue!24}.32 & \cellcolor{hblue!59}\textbf{.56} & -.01 & -.01 & -.01 & -.01 & -.01 & \cellcolor{hblue!4}.12 & .00 & \cellcolor{hblue!25}.33 & \cellcolor{hblue!59}\textbf{.56} & -.01 & -.01 & -.01 & -.01 & -.01 & -- & -- & -- & \cellcolor{hblue!78}\textbf{.66} & .00 & .00 & -.01 & -.01 & -.01 & -- & -- & -- & \cellcolor{hblue!81}\textbf{.67} & .00 & -.01 & -.01 & -.01 & -.01 \\
 & $10^{4}$ & \cellcolor{hblue!8}.17 & -.01 & .00 & \cellcolor{hblue!22}.31 & \cellcolor{hblue!58}\textbf{.55} & -.01 & -.01 & -.01 & -.01 & \cellcolor{hblue!4}.12 & -.01 & .00 & \cellcolor{hblue!24}.33 & \cellcolor{hblue!63}\textbf{.58} & .00 & -.01 & -.01 & -.01 & -- & -- & -- & \cellcolor{hblue!24}.33 & \cellcolor{hblue!45}\textbf{.48} & .00 & -.01 & -.01 & -.01 & -- & -- & -- & \cellcolor{hblue!24}.33 & \cellcolor{hblue!42}\textbf{.46} & .00 & -.01 & -.02 & -.01 \\
 & $10^{3}$ & \cellcolor{hblue!8}.17 & -.01 & -.01 & .00 & \cellcolor{hblue!21}.30 & \cellcolor{hblue!59}\textbf{.56} & -.01 & -.01 & -.01 & \cellcolor{hblue!4}.12 & -.01 & -.01 & .01 & \cellcolor{hblue!25}.34 & \cellcolor{hblue!63}\textbf{.58} & -.01 & -.01 & -.01 & -- & -- & -- & \cellcolor{hblue!4}.12 & \cellcolor{hblue!13}.22 & \cellcolor{hblue!43}\textbf{.46} & -.01 & -.01 & -.01 & -- & -- & -- & \cellcolor{hblue!5}.13 & \cellcolor{hblue!13}.23 & \cellcolor{hblue!38}\textbf{.43} & -.01 & -.01 & -.01 \\
 & $10^{2}$ & \cellcolor{hblue!8}.17 & -.01 & -.01 & -.01 & .00 & \cellcolor{hblue!22}.31 & \cellcolor{hblue!59}\textbf{.55} & -.01 & -.01 & \cellcolor{hblue!4}.12 & -.01 & -.01 & -.01 & .00 & \cellcolor{hblue!25}.34 & \cellcolor{hblue!60}\textbf{.56} & -.01 & -.02 & -- & -- & -- & \cellcolor{hblue!4}.12 & -.01 & \cellcolor{hblue!14}.23 & \cellcolor{hblue!36}\textbf{.42} & .00 & -.01 & -- & -- & -- & \cellcolor{hblue!5}.13 & -.01 & \cellcolor{hblue!13}.23 & \cellcolor{hblue!24}\textbf{.33} & -.01 & -.01 \\
 & $10^{1}$ & \cellcolor{hblue!8}.17 & -.01 & -.01 & -.01 & -.01 & .00 & \cellcolor{hblue!21}.30 & \cellcolor{hblue!56}\textbf{.54} & .00 & \cellcolor{hblue!4}.12 & -.01 & -.01 & -.01 & -.01 & -.01 & \cellcolor{hblue!24}.32 & \cellcolor{hblue!55}\textbf{.54} & .00 & -- & -- & -- & \cellcolor{hblue!4}.12 & -.01 & -.01 & \cellcolor{hblue!10}.20 & \cellcolor{hblue!44}\textbf{.47} & -.01 & -- & -- & -- & \cellcolor{hblue!5}.13 & -.01 & -.01 & \cellcolor{hblue!7}.16 & \cellcolor{hblue!26}\textbf{.34} & -.01 \\
 & $10^{0}$ & \cellcolor{hblue!8}.17 & -.01 & -.01 & -.01 & -.01 & -.01 & -.01 & \cellcolor{hblue!21}.30 & \cellcolor{hblue!81}\textbf{.67} & \cellcolor{hblue!5}.13 & -.01 & -.01 & -.01 & -.01 & -.01 & -.01 & \cellcolor{hblue!22}.31 & \cellcolor{hblue!79}\textbf{.66} & -- & -- & -- & \cellcolor{hblue!5}.12 & -.01 & .00 & .00 & \cellcolor{hblue!11}.21 & \cellcolor{hblue!61}\textbf{.57} & -- & -- & -- & \cellcolor{hblue!5}.12 & -.01 & -.01 & -.01 & \cellcolor{hblue!8}.17 & \cellcolor{hblue!29}\textbf{.37} \\
\cmidrule(l{2pt}){1-38}
\multirow{9}{*}{\rotatebox[origin=c]{90}{\large\textbf{Other Fits}}}
 & place-scaled circle & \cellcolor{hblue!36}.42 & \cellcolor{hblue!19}.29 & \cellcolor{hblue!22}.31 & \cellcolor{hblue!20}.30 & \cellcolor{hblue!20}.30 & \cellcolor{hblue!21}.30 & \cellcolor{hblue!20}.30 & \cellcolor{hblue!18}.28 & \cellcolor{hblue!21}.31 & \cellcolor{hblue!30}.37 & \cellcolor{hblue!22}.31 & \cellcolor{hblue!24}.32 & \cellcolor{hblue!22}.31 & \cellcolor{hblue!24}.33 & \cellcolor{hblue!24}.33 & \cellcolor{hblue!23}.32 & \cellcolor{hblue!20}.30 & \cellcolor{hblue!23}.32 & -- & -- & -- & \cellcolor{hblue!24}.33 & \cellcolor{hblue!13}.23 & \cellcolor{hblue!14}.24 & \cellcolor{hblue!10}.20 & \cellcolor{hblue!10}.20 & \cellcolor{hblue!11}.21 & -- & -- & -- & \cellcolor{hblue!25}.33 & \cellcolor{hblue!13}.23 & \cellcolor{hblue!14}.24 & \cellcolor{hblue!8}.17 & \cellcolor{hblue!8}.17 & \cellcolor{hblue!8}.17 \\
 & normal helix & \cellcolor{hblue!8}.17 & -.01 & -.01 & -.01 & -.01 & -.01 & -.01 & \cellcolor{hblue!21}.30 & \cellcolor{hblue!81}.67 & \cellcolor{hblue!5}.13 & -.01 & -.01 & -.01 & -.01 & -.01 & -.01 & \cellcolor{hblue!22}.31 & \cellcolor{hblue!79}.66 & -- & -- & -- & \cellcolor{hblue!5}.12 & -.01 & .00 & .00 & \cellcolor{hblue!11}.21 & \cellcolor{hblue!61}.57 & -- & -- & -- & \cellcolor{hblue!5}.12 & -.01 & -.01 & -.01 & \cellcolor{hblue!8}.17 & \cellcolor{hblue!29}.37 \\
 & circle & \cellcolor{hblue!9}.18 & .00 & .00 & .00 & .00 & .00 & -.01 & .01 & \cellcolor{hblue!21}.31 & \cellcolor{hblue!5}.13 & .00 & .00 & .00 & .00 & -.01 & -.01 & .01 & \cellcolor{hblue!23}.32 & -- & -- & -- & \cellcolor{hblue!5}.13 & .00 & .00 & .00 & .00 & \cellcolor{hblue!11}.21 & -- & -- & -- & \cellcolor{hblue!5}.13 & .00 & -.01 & -.01 & -.01 & \cellcolor{hblue!8}.17 \\
 & log($y$) & \cellcolor{hblue!9}.18 & .00 & .00 & .00 & .00 & .00 & .00 & .00 & .00 & \cellcolor{hblue!5}.14 & .00 & .00 & .00 & .00 & .00 & .00 & .00 & .00 & -- & -- & -- & \cellcolor{hblue!5}.13 & .00 & .00 & .00 & .00 & .00 & -- & -- & -- & \cellcolor{hblue!5}.13 & .00 & .00 & .00 & .00 & .00 \\
 & linear($y$) & \cellcolor{hblue!9}.18 & .00 & .00 & .00 & .00 & .00 & .00 & .00 & .00 & \cellcolor{hblue!5}.13 & .00 & .00 & .00 & .00 & .00 & .00 & .00 & .00 & -- & -- & -- & \cellcolor{hblue!5}.13 & .00 & .00 & .00 & .00 & .00 & -- & -- & -- & \cellcolor{hblue!5}.13 & .00 & .00 & .00 & .00 & .00 \\
 & polynomial & \cellcolor{hblue!90}.75 & .03 & -.01 & -.01 & -.01 & -.01 & -.01 & -.01 & -.01 & \cellcolor{hblue!90}.74 & .03 & -.01 & -.01 & -.01 & -.01 & -.01 & -.01 & -.01 & -- & -- & -- & \cellcolor{hblue!85}.69 & .02 & -.01 & -.01 & -.01 & -.01 & -- & -- & -- & \cellcolor{hblue!88}.70 & .01 & -.01 & -.01 & -.01 & -.01 \\
 & cubic B-spline & \cellcolor{hblue!90}.81 & .02 & -.01 & -.01 & -.01 & -.01 & -.01 & -.01 & -.01 & \cellcolor{hblue!90}.81 & .02 & -.01 & -.01 & -.01 & -.01 & -.01 & -.01 & -.01 & -- & -- & -- & \cellcolor{hblue!90}.73 & .01 & -.01 & -.01 & -.01 & -.01 & -- & -- & -- & \cellcolor{hblue!90}.74 & .01 & -.01 & -.01 & -.01 & -.01 \\
 & free-period helix & \cellcolor{hblue!90}.87 & \cellcolor{hblue!81}.67 & \cellcolor{hblue!84}.69 & \cellcolor{hblue!81}.67 & \cellcolor{hblue!77}.65 & \cellcolor{hblue!78}.65 & \cellcolor{hblue!79}.66 & \cellcolor{hblue!78}.65 & \cellcolor{hblue!90}.82 & \cellcolor{hblue!90}.86 & \cellcolor{hblue!90}.76 & \cellcolor{hblue!86}.69 & \cellcolor{hblue!81}.67 & \cellcolor{hblue!82}.68 & \cellcolor{hblue!82}.67 & \cellcolor{hblue!82}.67 & \cellcolor{hblue!78}.65 & \cellcolor{hblue!90}.80 & -- & -- & -- & \cellcolor{hblue!90}.80 & \cellcolor{hblue!63}.58 & \cellcolor{hblue!55}.53 & \cellcolor{hblue!51}.51 & \cellcolor{hblue!62}.57 & \cellcolor{hblue!90}.75 & -- & -- & -- & \cellcolor{hblue!90}.82 & \cellcolor{hblue!65}.59 & \cellcolor{hblue!56}.54 & \cellcolor{hblue!33}.40 & \cellcolor{hblue!40}.44 & \cellcolor{hblue!51}.51 \\
 & digit category & \cellcolor{hblue!90}.93 & \cellcolor{hblue!90}.92 & \cellcolor{hblue!90}.91 & \cellcolor{hblue!90}.90 & \cellcolor{hblue!90}.90 & \cellcolor{hblue!90}.90 & \cellcolor{hblue!90}.91 & \cellcolor{hblue!90}.90 & \cellcolor{hblue!90}.96 & \cellcolor{hblue!90}.93 & \cellcolor{hblue!90}.94 & \cellcolor{hblue!90}.93 & \cellcolor{hblue!90}.91 & \cellcolor{hblue!90}.92 & \cellcolor{hblue!90}.92 & \cellcolor{hblue!90}.92 & \cellcolor{hblue!90}.91 & \cellcolor{hblue!90}.96 & -- & -- & -- & \cellcolor{hblue!90}.91 & \cellcolor{hblue!90}.80 & \cellcolor{hblue!90}.72 & \cellcolor{hblue!89}.71 & \cellcolor{hblue!90}.84 & \cellcolor{hblue!90}.93 & -- & -- & -- & \cellcolor{hblue!90}.92 & \cellcolor{hblue!90}.84 & \cellcolor{hblue!90}.73 & \cellcolor{hblue!60}.56 & \cellcolor{hblue!71}.62 & \cellcolor{hblue!78}.66 \\
\midrule
\multicolumn{38}{l}{\cellcolor{hgray}\large\textbf{Qwen2.5-7B-Instruct (L26)}} \\
\midrule
\multirow{9}{*}{\rotatebox[origin=c]{90}{\large\textbf{Place-Scaled Helix}}} & $10^{8}$ & \cellcolor{hblue!82}\textbf{.68} & .02 & -.01 & -.01 & -.01 & -.01 & -.01 & .00 & -.01 & \cellcolor{hblue!90}\textbf{.71} & .02 & .00 & -.01 & .00 & -.01 & .00 & -.01 & .00 & -- & -- & -- & -- & -- & -- & -- & -- & -- & -- & -- & -- & -- & -- & -- & -- & -- & -- \\
 & $10^{7}$ & \cellcolor{hblue!43}.46 & \cellcolor{hblue!54}\textbf{.53} & -.01 & -.01 & -.01 & -.01 & -.01 & -.01 & -.01 & \cellcolor{hblue!42}.46 & \cellcolor{hblue!58}\textbf{.55} & .00 & -.01 & -.01 & -.01 & -.01 & -.01 & -.01 & -- & -- & -- & -- & -- & -- & -- & -- & -- & -- & -- & -- & -- & -- & -- & -- & -- & -- \\
 & $10^{6}$ & \cellcolor{hblue!11}.21 & \cellcolor{hblue!23}.32 & \cellcolor{hblue!57}\textbf{.55} & -.01 & -.01 & -.01 & -.01 & -.01 & -.01 & \cellcolor{hblue!12}.21 & \cellcolor{hblue!22}.31 & \cellcolor{hblue!56}\textbf{.54} & -.01 & -.01 & -.01 & -.01 & -.01 & -.01 & -- & -- & -- & -- & -- & -- & -- & -- & -- & -- & -- & -- & -- & -- & -- & -- & -- & -- \\
 & $10^{5}$ & \cellcolor{hblue!7}.16 & \cellcolor{hblue!1}.06 & \cellcolor{hblue!19}.29 & \cellcolor{hblue!50}\textbf{.51} & -.01 & -.01 & -.01 & -.01 & -.01 & \cellcolor{hblue!9}.19 & .03 & \cellcolor{hblue!19}.28 & \cellcolor{hblue!49}\textbf{.50} & .00 & -.01 & -.01 & -.01 & -.01 & -- & -- & -- & \cellcolor{hblue!71}\textbf{.62} & \cellcolor{hblue!1}.03 & .00 & -.01 & -.01 & -.01 & -- & -- & -- & \cellcolor{hblue!78}\textbf{.65} & .03 & .00 & -.01 & -.01 & -.01 \\
 & $10^{4}$ & \cellcolor{hblue!7}.16 & -.01 & \cellcolor{hblue!1}.04 & \cellcolor{hblue!22}.31 & \cellcolor{hblue!45}\textbf{.48} & .00 & -.01 & -.01 & -.01 & \cellcolor{hblue!10}.19 & -.01 & \cellcolor{hblue!1}.04 & \cellcolor{hblue!21}.30 & \cellcolor{hblue!52}\textbf{.52} & .00 & -.01 & -.01 & -.01 & -- & -- & -- & \cellcolor{hblue!26}.34 & \cellcolor{hblue!37}\textbf{.42} & .00 & -.01 & -.01 & -.01 & -- & -- & -- & \cellcolor{hblue!26}.35 & \cellcolor{hblue!27}\textbf{.35} & .00 & -.01 & -.01 & -.01 \\
 & $10^{3}$ & \cellcolor{hblue!7}.15 & -.01 & -.01 & \cellcolor{hblue!2}.06 & \cellcolor{hblue!19}.28 & \cellcolor{hblue!48}\textbf{.49} & -.01 & -.01 & -.01 & \cellcolor{hblue!9}.19 & -.01 & -.01 & \cellcolor{hblue!1}.06 & \cellcolor{hblue!22}.31 & \cellcolor{hblue!57}\textbf{.54} & .00 & -.01 & -.01 & -- & -- & -- & \cellcolor{hblue!6}.15 & \cellcolor{hblue!13}.22 & \cellcolor{hblue!17}\textbf{.27} & -.01 & -.01 & -.01 & -- & -- & -- & \cellcolor{hblue!6}.14 & \cellcolor{hblue!9}.18 & \cellcolor{hblue!8}\textbf{.17} & .00 & -.01 & -.01 \\
 & $10^{2}$ & \cellcolor{hblue!7}.16 & -.01 & -.01 & -.01 & \cellcolor{hblue!1}.06 & \cellcolor{hblue!16}.26 & \cellcolor{hblue!47}\textbf{.49} & -.01 & -.01 & \cellcolor{hblue!9}.19 & -.01 & -.01 & -.01 & \cellcolor{hblue!1}.04 & \cellcolor{hblue!19}.28 & \cellcolor{hblue!57}\textbf{.55} & -.01 & -.01 & -- & -- & -- & \cellcolor{hblue!6}.14 & .02 & \cellcolor{hblue!4}.12 & \cellcolor{hblue!18}\textbf{.28} & -.01 & -.01 & -- & -- & -- & \cellcolor{hblue!5}.13 & .01 & \cellcolor{hblue!2}.07 & \cellcolor{hblue!8}\textbf{.18} & .00 & -.01 \\
 & $10^{1}$ & \cellcolor{hblue!7}.16 & -.01 & -.01 & -.01 & -.01 & .03 & \cellcolor{hblue!15}.25 & \cellcolor{hblue!51}\textbf{.51} & -.01 & \cellcolor{hblue!9}.19 & -.01 & -.01 & -.01 & -.01 & .02 & \cellcolor{hblue!18}.28 & \cellcolor{hblue!54}\textbf{.53} & .00 & -- & -- & -- & \cellcolor{hblue!5}.14 & .02 & .00 & \cellcolor{hblue!3}.11 & \cellcolor{hblue!21}\textbf{.30} & .00 & -- & -- & -- & \cellcolor{hblue!6}.14 & .01 & -.01 & \cellcolor{hblue!1}.06 & \cellcolor{hblue!8}\textbf{.17} & .00 \\
 & $10^{0}$ & \cellcolor{hblue!7}.16 & -.01 & -.01 & -.01 & -.01 & -.01 & \cellcolor{hblue!1}.03 & \cellcolor{hblue!16}.26 & \cellcolor{hblue!59}\textbf{.55} & \cellcolor{hblue!9}.19 & -.01 & .00 & -.01 & .00 & -.01 & .02 & \cellcolor{hblue!17}.26 & \cellcolor{hblue!68}\textbf{.60} & -- & -- & -- & \cellcolor{hblue!6}.15 & .02 & .01 & .02 & \cellcolor{hblue!5}.13 & \cellcolor{hblue!49}\textbf{.50} & -- & -- & -- & \cellcolor{hblue!5}.14 & .01 & .00 & .00 & \cellcolor{hblue!2}.07 & \cellcolor{hblue!11}\textbf{.21} \\
\cmidrule(l{2pt}){1-38}
\multirow{9}{*}{\rotatebox[origin=c]{90}{\large\textbf{Other Fits}}}
 & place-scaled circle & \cellcolor{hblue!34}.40 & \cellcolor{hblue!15}.24 & \cellcolor{hblue!14}.24 & \cellcolor{hblue!13}.23 & \cellcolor{hblue!11}.20 & \cellcolor{hblue!12}.22 & \cellcolor{hblue!11}.20 & \cellcolor{hblue!12}.22 & \cellcolor{hblue!12}.22 & \cellcolor{hblue!38}.43 & \cellcolor{hblue!17}.27 & \cellcolor{hblue!14}.23 & \cellcolor{hblue!12}.22 & \cellcolor{hblue!15}.25 & \cellcolor{hblue!15}.24 & \cellcolor{hblue!15}.25 & \cellcolor{hblue!13}.23 & \cellcolor{hblue!13}.23 & -- & -- & -- & \cellcolor{hblue!25}.34 & \cellcolor{hblue!13}.23 & \cellcolor{hblue!4}.12 & \cellcolor{hblue!4}.11 & \cellcolor{hblue!3}.10 & \cellcolor{hblue!8}.17 & -- & -- & -- & \cellcolor{hblue!26}.34 & \cellcolor{hblue!9}.19 & \cellcolor{hblue!2}.07 & \cellcolor{hblue!2}.07 & \cellcolor{hblue!1}.06 & \cellcolor{hblue!2}.07 \\
 & normal helix & \cellcolor{hblue!7}.16 & -.01 & -.01 & -.01 & -.01 & -.01 & \cellcolor{hblue!1}.03 & \cellcolor{hblue!16}.26 & \cellcolor{hblue!59}.55 & \cellcolor{hblue!9}.19 & -.01 & .00 & -.01 & .00 & -.01 & .02 & \cellcolor{hblue!17}.26 & \cellcolor{hblue!68}.60 & -- & -- & -- & \cellcolor{hblue!6}.15 & .02 & .01 & .02 & \cellcolor{hblue!5}.13 & \cellcolor{hblue!49}.50 & -- & -- & -- & \cellcolor{hblue!5}.14 & .01 & .00 & .00 & \cellcolor{hblue!2}.07 & \cellcolor{hblue!11}.21 \\
 & circle & \cellcolor{hblue!7}.16 & .00 & .00 & .00 & -.01 & -.01 & .00 & .03 & \cellcolor{hblue!12}.22 & \cellcolor{hblue!10}.20 & .00 & .00 & .00 & .00 & -.01 & .00 & .03 & \cellcolor{hblue!13}.23 & -- & -- & -- & \cellcolor{hblue!6}.15 & .02 & .00 & .00 & .00 & \cellcolor{hblue!8}.17 & -- & -- & -- & \cellcolor{hblue!6}.14 & .02 & .00 & .00 & .00 & \cellcolor{hblue!2}.07 \\
 & log($y$) & \cellcolor{hblue!6}.15 & .00 & .00 & .00 & .00 & .00 & .00 & .00 & .00 & \cellcolor{hblue!9}.19 & .00 & .00 & .00 & .00 & .00 & .00 & .00 & .00 & -- & -- & -- & \cellcolor{hblue!5}.14 & .03 & .00 & .00 & .00 & .00 & -- & -- & -- & \cellcolor{hblue!5}.13 & .02 & .00 & .00 & .00 & .00 \\
 & linear($y$) & \cellcolor{hblue!7}.16 & .00 & .00 & .00 & .00 & .00 & .00 & .00 & .00 & \cellcolor{hblue!10}.20 & .00 & .00 & .00 & .00 & .00 & .00 & .00 & .00 & -- & -- & -- & \cellcolor{hblue!6}.15 & .02 & .00 & .00 & .00 & .00 & -- & -- & -- & \cellcolor{hblue!6}.14 & .02 & .00 & .00 & .00 & .00 \\
 & polynomial & \cellcolor{hblue!87}.70 & .03 & .00 & -.01 & -.01 & .00 & .00 & .00 & -.01 & \cellcolor{hblue!90}.73 & .03 & .00 & .00 & .00 & .00 & .00 & -.01 & .00 & -- & -- & -- & \cellcolor{hblue!75}.64 & \cellcolor{hblue!1}.04 & -.01 & -.01 & -.01 & -.01 & -- & -- & -- & \cellcolor{hblue!84}.69 & \cellcolor{hblue!1}.03 & .00 & -.01 & -.01 & -.01 \\
 & cubic B-spline & \cellcolor{hblue!90}.74 & .02 & .00 & -.01 & -.01 & -.01 & -.01 & .00 & -.01 & \cellcolor{hblue!90}.78 & .02 & .00 & -.01 & -.01 & -.01 & .00 & -.01 & .00 & -- & -- & -- & \cellcolor{hblue!79}.66 & .03 & -.01 & -.01 & -.01 & -.01 & -- & -- & -- & \cellcolor{hblue!90}.71 & .03 & -.01 & -.01 & -.01 & -.01 \\
 & free-period helix & \cellcolor{hblue!90}.75 & \cellcolor{hblue!71}.62 & \cellcolor{hblue!74}.64 & \cellcolor{hblue!66}.59 & \cellcolor{hblue!56}.54 & \cellcolor{hblue!62}.57 & \cellcolor{hblue!59}.55 & \cellcolor{hblue!63}.58 & \cellcolor{hblue!81}.67 & \cellcolor{hblue!90}.81 & \cellcolor{hblue!74}.63 & \cellcolor{hblue!71}.62 & \cellcolor{hblue!65}.59 & \cellcolor{hblue!63}.58 & \cellcolor{hblue!65}.59 & \cellcolor{hblue!72}.62 & \cellcolor{hblue!69}.61 & \cellcolor{hblue!90}.71 & -- & -- & -- & \cellcolor{hblue!89}.71 & \cellcolor{hblue!42}.46 & \cellcolor{hblue!21}.30 & \cellcolor{hblue!22}.31 & \cellcolor{hblue!27}.35 & \cellcolor{hblue!68}.60 & -- & -- & -- & \cellcolor{hblue!90}.76 & \cellcolor{hblue!34}.40 & \cellcolor{hblue!10}.20 & \cellcolor{hblue!12}.22 & \cellcolor{hblue!11}.21 & \cellcolor{hblue!16}.26 \\
 & digit category & \cellcolor{hblue!90}.80 & \cellcolor{hblue!90}.78 & \cellcolor{hblue!90}.79 & \cellcolor{hblue!90}.75 & \cellcolor{hblue!81}.67 & \cellcolor{hblue!90}.73 & \cellcolor{hblue!85}.69 & \cellcolor{hblue!90}.74 & \cellcolor{hblue!90}.84 & \cellcolor{hblue!90}.85 & \cellcolor{hblue!90}.81 & \cellcolor{hblue!90}.79 & \cellcolor{hblue!90}.73 & \cellcolor{hblue!90}.75 & \cellcolor{hblue!90}.76 & \cellcolor{hblue!90}.81 & \cellcolor{hblue!90}.79 & \cellcolor{hblue!90}.85 & -- & -- & -- & \cellcolor{hblue!90}.77 & \cellcolor{hblue!58}.55 & \cellcolor{hblue!32}.39 & \cellcolor{hblue!33}.40 & \cellcolor{hblue!43}.46 & \cellcolor{hblue!90}.71 & -- & -- & -- & \cellcolor{hblue!90}.81 & \cellcolor{hblue!52}.52 & \cellcolor{hblue!18}.28 & \cellcolor{hblue!23}.32 & \cellcolor{hblue!22}.31 & \cellcolor{hblue!29}.36 \\
\bottomrule
\end{tabular}}
\caption{\textbf{5-fold CV $R^2$ Fit on Single-Digit Tokenizer.} Each column is an answer token (the place it emits) across 4 tasks. Each row fits that token's 20-dim subspace with the place-scaled helix built for place $10^p$ (the Place-Scaled Helix rows) or with another fit.}
\label{tab:cross_place_grid_single}
\end{table*}

\definecolor{hgray}{HTML}{ECEEF1}
\definecolor{horange}{HTML}{F8A600}
\definecolor{opadd}{HTML}{06D6A0}
\definecolor{opsub}{HTML}{FFB703}
\definecolor{opmul}{HTML}{9B5DE5}
\definecolor{opdiv}{HTML}{EF476F}
\providecommand{\opicon}[3]{\tikz[baseline=-0.6ex,x=1em,y=1em,line cap=round,line width=2.6pt]{\begin{scope}[shift={(0.07,-0.07)}]\draw[#1!55!black] #2;\fill[#1!55!black] #3;\end{scope}\draw[#1] #2;\fill[#1] #3;}}
\begin{table*}[t]
\centering
\setlength{\tabcolsep}{2.5pt}
\renewcommand{\arraystretch}{1.15}
\setlength{\aboverulesep}{0pt}\setlength{\belowrulesep}{0pt}
\resizebox{0.8\textwidth}{!}{%
\begin{tabular}{cc|ccc|ccc|ccc|ccc}
\toprule
\rowcolor{hgray}
\multicolumn{2}{l|}{\Large\textbf{Token} $\rightarrow$} & \multicolumn{3}{c|}{\rule{0pt}{1.6em}\Large\opicon{opadd}{(-.38,0)--(.38,0) (0,-.38)--(0,.38)}{}} & \multicolumn{3}{c|}{\rule{0pt}{1.6em}\Large\opicon{opsub}{(-.38,0)--(.38,0)}{}} & \multicolumn{3}{c|}{\rule{0pt}{1.6em}\Large\opicon{opmul}{(-.29,-.29)--(.29,.29) (-.29,.29)--(.29,-.29)}{}} & \multicolumn{3}{c}{\rule{0pt}{1.6em}\Large\opicon{opdiv}{(-.38,0)--(.38,0)}{(0,.35) circle (.14) (0,-.35) circle (.14)}} \\
\rowcolor{hgray}
\multicolumn{2}{l|}{\Large\textbf{Fit} $\downarrow$} & \large\textbf{$10^{8}$--$10^{6}$} & \large\textbf{$10^{5}$--$10^{3}$} & \large\textbf{$10^{2}$--$10^{0}$} & \large\textbf{$10^{8}$--$10^{6}$} & \large\textbf{$10^{5}$--$10^{3}$} & \large\textbf{$10^{2}$--$10^{0}$} & \large\textbf{$10^{8}$--$10^{6}$} & \large\textbf{$10^{5}$--$10^{3}$} & \large\textbf{$10^{2}$--$10^{0}$} & \large\textbf{$10^{8}$--$10^{6}$} & \large\textbf{$10^{5}$--$10^{3}$} & \large\textbf{$10^{2}$--$10^{0}$} \\
\midrule
\multicolumn{14}{l}{\cellcolor{hgray}\large\textbf{Llama-3.1-8B (L21)}} \\
\midrule
\multirow{9}{*}{\rotatebox[origin=c]{90}{\large\textbf{Place-Scaled Helix}}} & -- & \cellcolor{horange!33}\textbf{.28} & .00 & -.01 & \cellcolor{horange!32}\textbf{.28} & .00 & -.01 & -- & -- & -- & -- & -- & -- \\
 & -- & \cellcolor{horange!69}\textbf{.43} & -.01 & -.01 & \cellcolor{horange!63}\textbf{.41} & .00 & -.01 & -- & -- & -- & -- & -- & -- \\
 & $10^{6}$ & \cellcolor{horange!67}\textbf{.42} & -.01 & -.01 & \cellcolor{horange!66}\textbf{.42} & .00 & -.01 & -- & -- & -- & -- & -- & -- \\
 & -- & \cellcolor{horange!12}.16 & \cellcolor{horange!10}\textbf{.14} & -.01 & \cellcolor{horange!15}.18 & \cellcolor{horange!10}\textbf{.14} & -.01 & -- & \cellcolor{horange!16}\textbf{.18} & -.01 & -- & \cellcolor{horange!14}\textbf{.17} & .01 \\
 & -- & \cellcolor{horange!2}.05 & \cellcolor{horange!54}\textbf{.37} & -.01 & \cellcolor{horange!3}.06 & \cellcolor{horange!54}\textbf{.37} & -.01 & -- & \cellcolor{horange!33}\textbf{.28} & -.01 & -- & \cellcolor{horange!26}\textbf{.25} & .01 \\
 & $10^{3}$ & \cellcolor{horange!2}.05 & \cellcolor{horange!68}\textbf{.43} & -.01 & \cellcolor{horange!3}.06 & \cellcolor{horange!61}\textbf{.40} & -.01 & -- & \cellcolor{horange!14}\textbf{.17} & .00 & -- & \cellcolor{horange!7}\textbf{.11} & \cellcolor{horange!1}.03 \\
 & -- & \cellcolor{horange!2}.05 & \cellcolor{horange!9}.13 & \cellcolor{horange!6}\textbf{.10} & \cellcolor{horange!2}.06 & \cellcolor{horange!7}.11 & \cellcolor{horange!9}\textbf{.13} & -- & \cellcolor{horange!3}.07 & \cellcolor{horange!1}\textbf{.04} & -- & \cellcolor{horange!1}.04 & \cellcolor{horange!2}\textbf{.05} \\
 & -- & \cellcolor{horange!2}.05 & -.01 & \cellcolor{horange!64}\textbf{.42} & \cellcolor{horange!3}.06 & -.01 & \cellcolor{horange!76}\textbf{.46} & -- & \cellcolor{horange!1}.04 & \cellcolor{horange!8}\textbf{.12} & -- & \cellcolor{horange!1}.03 & \cellcolor{horange!2}\textbf{.05} \\
 & $10^{0}$ & \cellcolor{horange!2}.06 & -.01 & \cellcolor{horange!73}\textbf{.45} & \cellcolor{horange!3}.06 & -.01 & \cellcolor{horange!69}\textbf{.43} & -- & \cellcolor{horange!2}.06 & \cellcolor{horange!34}\textbf{.29} & -- & \cellcolor{horange!1}.03 & \cellcolor{horange!3}\textbf{.07} \\
\cmidrule(l{2pt}){1-14}
\multirow{9}{*}{\rotatebox[origin=c]{90}{\large\textbf{Other Fits}}}
 & place-scaled circle & \cellcolor{horange!14}.17 & \cellcolor{horange!9}.13 & \cellcolor{horange!8}.12 & \cellcolor{horange!16}.18 & \cellcolor{horange!8}.12 & \cellcolor{horange!6}.11 & -- & \cellcolor{horange!3}.07 & \cellcolor{horange!2}.05 & -- & \cellcolor{horange!1}.04 & .02 \\
 & normal helix & \cellcolor{horange!2}.06 & -.01 & \cellcolor{horange!73}.45 & \cellcolor{horange!3}.06 & -.01 & \cellcolor{horange!69}.43 & -- & \cellcolor{horange!2}.06 & \cellcolor{horange!34}.29 & -- & \cellcolor{horange!1}.03 & \cellcolor{horange!3}.07 \\
 & circle & \cellcolor{horange!2}.06 & -.01 & \cellcolor{horange!8}.12 & \cellcolor{horange!3}.07 & .00 & \cellcolor{horange!6}.11 & -- & \cellcolor{horange!2}.05 & \cellcolor{horange!2}.05 & -- & \cellcolor{horange!1}.04 & .02 \\
 & log($y$) & \cellcolor{horange!2}.06 & .00 & .00 & \cellcolor{horange!3}.07 & .00 & .00 & -- & \cellcolor{horange!2}.05 & .00 & -- & \cellcolor{horange!1}.04 & .01 \\
 & linear($y$) & \cellcolor{horange!3}.06 & .00 & .00 & \cellcolor{horange!3}.07 & .00 & .00 & -- & \cellcolor{horange!2}.05 & .00 & -- & \cellcolor{horange!1}.04 & .01 \\
 & polynomial & \cellcolor{horange!43}.33 & .00 & -.01 & \cellcolor{horange!40}.31 & .00 & -.01 & -- & \cellcolor{horange!17}.19 & .00 & -- & \cellcolor{horange!14}.17 & .00 \\
 & cubic B-spline & \cellcolor{horange!44}.33 & .00 & -.01 & \cellcolor{horange!40}.32 & .00 & -.01 & -- & \cellcolor{horange!17}.19 & -.01 & -- & \cellcolor{horange!15}.17 & .00 \\
 & free-period helix & \cellcolor{horange!90}.54 & \cellcolor{horange!80}.47 & \cellcolor{horange!90}.51 & \cellcolor{horange!90}.51 & \cellcolor{horange!76}.46 & \cellcolor{horange!88}.50 & -- & \cellcolor{horange!38}.31 & \cellcolor{horange!40}.32 & -- & \cellcolor{horange!33}.28 & \cellcolor{horange!3}.07 \\
 & digit category & \cellcolor{horange!90}.83 & \cellcolor{horange!90}.82 & \cellcolor{horange!90}.85 & \cellcolor{horange!90}.81 & \cellcolor{horange!90}.78 & \cellcolor{horange!90}.84 & -- & \cellcolor{horange!66}.42 & \cellcolor{horange!76}.46 & -- & \cellcolor{horange!47}.35 & \cellcolor{horange!6}.11 \\
\midrule
\multicolumn{14}{l}{\cellcolor{hgray}\large\textbf{Idefics3-8B-Llama3 (L20)}} \\
\midrule
\multirow{9}{*}{\rotatebox[origin=c]{90}{\large\textbf{Place-Scaled Helix}}} & -- & \cellcolor{horange!35}\textbf{.29} & .00 & -.01 & \cellcolor{horange!43}\textbf{.33} & .00 & .00 & -- & -- & -- & -- & -- & -- \\
 & -- & \cellcolor{horange!49}\textbf{.35} & -.01 & -.01 & \cellcolor{horange!50}\textbf{.36} & .00 & -.01 & -- & -- & -- & -- & -- & -- \\
 & $10^{6}$ & \cellcolor{horange!90}\textbf{.51} & .00 & -.01 & \cellcolor{horange!71}\textbf{.44} & .00 & -.01 & -- & -- & -- & -- & -- & -- \\
 & -- & \cellcolor{horange!22}.22 & \cellcolor{horange!11}\textbf{.15} & -.01 & \cellcolor{horange!17}.19 & \cellcolor{horange!12}\textbf{.15} & -.01 & -- & \cellcolor{horange!14}\textbf{.17} & .00 & -- & \cellcolor{horange!20}\textbf{.21} & .01 \\
 & -- & \cellcolor{horange!5}.10 & \cellcolor{horange!46}\textbf{.34} & .00 & \cellcolor{horange!4}.08 & \cellcolor{horange!49}\textbf{.35} & .00 & -- & \cellcolor{horange!5}\textbf{.09} & .00 & -- & \cellcolor{horange!5}\textbf{.09} & .00 \\
 & $10^{3}$ & \cellcolor{horange!5}.09 & \cellcolor{horange!69}\textbf{.43} & .00 & \cellcolor{horange!3}.07 & \cellcolor{horange!67}\textbf{.42} & .01 & -- & \cellcolor{horange!4}\textbf{.08} & .00 & -- & \cellcolor{horange!2}\textbf{.05} & \cellcolor{horange!1}.03 \\
 & -- & \cellcolor{horange!5}.09 & \cellcolor{horange!7}.11 & \cellcolor{horange!13}\textbf{.16} & \cellcolor{horange!3}.07 & \cellcolor{horange!7}.11 & \cellcolor{horange!14}\textbf{.17} & -- & \cellcolor{horange!1}.03 & \cellcolor{horange!1}\textbf{.03} & -- & .02 & \textbf{.01} \\
 & -- & \cellcolor{horange!5}.09 & -.01 & \cellcolor{horange!71}\textbf{.44} & \cellcolor{horange!4}.08 & .00 & \cellcolor{horange!71}\textbf{.44} & -- & .02 & \cellcolor{horange!2}\textbf{.06} & -- & .01 & \textbf{.01} \\
 & $10^{0}$ & \cellcolor{horange!5}.09 & -.01 & \cellcolor{horange!56}\textbf{.38} & \cellcolor{horange!4}.08 & -.01 & \cellcolor{horange!62}\textbf{.41} & -- & \cellcolor{horange!1}.04 & \cellcolor{horange!35}\textbf{.29} & -- & .02 & \cellcolor{horange!1}\textbf{.03} \\
\cmidrule(l{2pt}){1-14}
\multirow{9}{*}{\rotatebox[origin=c]{90}{\large\textbf{Other Fits}}}
 & place-scaled circle & \cellcolor{horange!22}.22 & \cellcolor{horange!7}.11 & \cellcolor{horange!5}.10 & \cellcolor{horange!17}.19 & \cellcolor{horange!7}.11 & \cellcolor{horange!7}.11 & -- & \cellcolor{horange!1}.04 & \cellcolor{horange!1}.04 & -- & .02 & .01 \\
 & normal helix & \cellcolor{horange!5}.09 & -.01 & \cellcolor{horange!56}.38 & \cellcolor{horange!4}.08 & -.01 & \cellcolor{horange!62}.41 & -- & \cellcolor{horange!1}.04 & \cellcolor{horange!35}.29 & -- & .02 & \cellcolor{horange!1}.03 \\
 & circle & \cellcolor{horange!5}.10 & .00 & \cellcolor{horange!5}.10 & \cellcolor{horange!4}.08 & .00 & \cellcolor{horange!7}.11 & -- & \cellcolor{horange!1}.03 & \cellcolor{horange!1}.04 & -- & .02 & .01 \\
 & log($y$) & \cellcolor{horange!5}.09 & .00 & .00 & \cellcolor{horange!3}.07 & .00 & .00 & -- & .02 & .01 & -- & .02 & .01 \\
 & linear($y$) & \cellcolor{horange!6}.10 & .00 & .00 & \cellcolor{horange!4}.08 & .00 & .00 & -- & \cellcolor{horange!1}.03 & .00 & -- & .02 & .01 \\
 & polynomial & \cellcolor{horange!40}.31 & .00 & -.01 & \cellcolor{horange!48}.35 & .00 & .00 & -- & \cellcolor{horange!12}.15 & .00 & -- & \cellcolor{horange!15}.17 & .01 \\
 & cubic B-spline & \cellcolor{horange!39}.31 & -.01 & -.01 & \cellcolor{horange!48}.35 & .00 & -.01 & -- & \cellcolor{horange!12}.16 & .00 & -- & \cellcolor{horange!15}.18 & .01 \\
 & free-period helix & \cellcolor{horange!90}.59 & \cellcolor{horange!90}.51 & \cellcolor{horange!90}.51 & \cellcolor{horange!90}.56 & \cellcolor{horange!87}.49 & \cellcolor{horange!90}.51 & -- & \cellcolor{horange!35}.29 & \cellcolor{horange!39}.31 & -- & \cellcolor{horange!66}.42 & \cellcolor{horange!2}.05 \\
 & digit category & \cellcolor{horange!90}.75 & \cellcolor{horange!90}.77 & \cellcolor{horange!90}.82 & \cellcolor{horange!90}.72 & \cellcolor{horange!90}.76 & \cellcolor{horange!90}.82 & -- & \cellcolor{horange!22}.22 & \cellcolor{horange!51}.36 & -- & \cellcolor{horange!22}.22 & .02 \\
\bottomrule
\end{tabular}}
\caption{\textbf{5-fold CV $R^2$ Fit on Multi-Digit Tokenizer.} Each column is an answer token (the place it emits). Each row fits that token's 20-dim subspace with the place-scaled helix built for place $10^{3p}$.}
\label{tab:cross_place_grid_multi}
\end{table*}

 \textbf{Which layers are causally relevant for numerical representations?}. To evaluate the fit we need to choose the layers where the fit has the maximum causal effect. To study at which layer the fit is formed, we show $R^2$ across all places for different fits in \figno{Fig. \ref{fig:layerfit}}. For Molmo2, the helix fits the model representations from Layer \textit{26} and saturates, this can be viewed as the formation of value around Layers 26-34 in \figno{Fig. \ref{fig:multi_token}}. This is consistent with prior findings that arithmetic results emerge in later layers of language models~\citep{yan2025additionmovementsmappinglayerwise,nikankin2025arithmeticalgorithmslanguagemodels,stolfo2023mechanisticinterpretationarithmeticreasoning}, as also suggested by the layer-wise output steerability in \figno{Fig.~\ref{fig:steeroperand}}. Based on IIA, we select layer 34 for Molmo2 for further evaluation of numerical structures. Further details are provided in the \textit{Supplementary}.

\textbf{What is a good fit for number representation?} After choosing the best layers, we evaluate the Fit on single-digit tokenizer \figno{Tab. \ref{tab:cross_place_grid_single}} and multi-digit tokenizer \figno{Tab. \ref{tab:cross_place_grid_multi}} on 4 arithmetic tasks, addition, subtraction, multiplication and division. For addition/subtraction we used the standard 9 digit numbers, whereas for multiplication/division, due to poor accuracy, we use 6 digit numbers instead. The place-scaled helix has two components, periodicity and periods that scale with place, and we test each against alternatives with a fixed form.

\textit{Place scaling.} The \textit{circle} has a single period $T=10$, and we designed \textit{place-scaled circle}, which scales it with place, $T=10\cdot10^{\gamma p}$. For Molmo2 addition, scaling raises the mean $R^2$ of the circle from $0.05$ to $0.31$ and of the helix from $0.12$ to $0.58$.

\textit{Periodicity.} We analysed parameter matched fit (9 basis functions) \textit{polynomial} and a \textit{cubic B-spline}  but have no periodic structure. They follow the leading digit, which changes slowly with $y$, but not the lower digits, which repeat every $10^{p+1}$ ($R^2\approx0$). This shows periodicity in the fit is important. 

\textbf{Is place scaling recovered from the data?} We designed two data-driven baselines, \textit{free-period helix}, which has the same form as place-scaled helix, but its four periods are chosen for each token independently by greedy forward selection using only the training fold. Nothing forces the periods to be shared across places. Yet for Molmo2, it selects $\{2,2.5,5,10\}\cdot10^{p}$ at every non-leading place, similar to place-scaled helix. Place scaling is thus recovered from the data without being imposed. \textit{Digit category} fits a free mean for each digit value (nine contrasts plus an intercept), which allows any geometry between the digits. Its ten means show a structure similar to that of the helix, with one of their top three principal components almost linear in the digit, and their periods $\{10,5,3.3,2.5,2\}\cdot10^{p}$ include three of ours. With more flexible geometry, both references achieve higher $R^2$ than the place-scaled helix by adding harmonics at the same place-specific scale. The place-scaled helix describes this code with a single rule across places, $T_0\cdot10^{\gamma p}$.

\textbf{How causally relevant is the quality of the fit?} $R^2$ metric would give us the measure of a good fit, but to check if model uses this fit, we show causal intervention accuracy by applying this fit. As shown in \figno{Tab. \ref{tab:iia_ops_summary}}, we compared fits across tokenizers and tasks, this shows the IIA averaged across places is higher for place-scaled helix compared to other fits. However, the multiplication and division show poor fit and causal effects on the multi-digit tokenizer; this shows additional structure exists for these tasks and models.

\definecolor{hgray}{HTML}{ECEEF1}
\definecolor{hblue}{HTML}{0A84E3}
\definecolor{horange}{HTML}{F8A600}
\definecolor{opadd}{HTML}{06D6A0}
\definecolor{opsub}{HTML}{FFB703}
\definecolor{opmul}{HTML}{9B5DE5}
\definecolor{opdiv}{HTML}{EF476F}
\providecommand{\opicon}[3]{\tikz[baseline=-0.6ex,x=1em,y=1em,line cap=round,line width=2.6pt]{\begin{scope}[shift={(0.07,-0.07)}]\draw[#1!55!black] #2;\fill[#1!55!black] #3;\end{scope}\draw[#1] #2;\fill[#1] #3;}}
\begin{table}[t]
\centering
\setlength{\tabcolsep}{4pt}
\renewcommand{\arraystretch}{1.3}
\setlength{\aboverulesep}{0pt}\setlength{\belowrulesep}{0pt}
\resizebox{\columnwidth}{!}{%
\begin{tabular}{c|cccc|cccc!{\vrule width 1.2pt}cccc|cccc}
\toprule
\rowcolor{hgray}
 & \multicolumn{8}{c!{\vrule width 1.2pt}}{\textbf{Single-digit tokenizer}} & \multicolumn{8}{c}{\textbf{Multi-digit tokenizer}} \\
\noalign{\global\arrayrulewidth=1.2pt}\hhline{>{\arrayrulecolor{hgray}}-|>{\arrayrulecolor{hblue}}-------->{\arrayrulecolor{horange}}--------}\noalign{\global\arrayrulewidth=0.4pt}\arrayrulecolor{black}
\rowcolor{hgray}
 & \multicolumn{4}{c|}{\textbf{Molmo2-8B (L34)}} & \multicolumn{4}{c!{\vrule width 1.2pt}}{\textbf{Qwen2.5-7B-Instruct (L26)}} & \multicolumn{4}{c|}{\textbf{Llama-3.1-8B (L21)}} & \multicolumn{4}{c}{\textbf{Idefics3-8B-Llama3 (L21)}} \\
\hhline{>{\arrayrulecolor{hgray}}-|>{\arrayrulecolor{hgray!40!gray}}----|----|----|----}\arrayrulecolor{black}
\rowcolor{hgray}
\multicolumn{1}{c|}{\multirow{-3}{*}{\Large\textbf{Fit}}} & \opicon{opadd}{(-.38,0)--(.38,0) (0,-.38)--(0,.38)}{} & \opicon{opsub}{(-.38,0)--(.38,0)}{} & \opicon{opmul}{(-.29,-.29)--(.29,.29) (-.29,.29)--(.29,-.29)}{} & \opicon{opdiv}{(-.38,0)--(.38,0)}{(0,.35) circle (.14) (0,-.35) circle (.14)} & \opicon{opadd}{(-.38,0)--(.38,0) (0,-.38)--(0,.38)}{} & \opicon{opsub}{(-.38,0)--(.38,0)}{} & \opicon{opmul}{(-.29,-.29)--(.29,.29) (-.29,.29)--(.29,-.29)}{} & \opicon{opdiv}{(-.38,0)--(.38,0)}{(0,.35) circle (.14) (0,-.35) circle (.14)} & \opicon{opadd}{(-.38,0)--(.38,0) (0,-.38)--(0,.38)}{} & \opicon{opsub}{(-.38,0)--(.38,0)}{} & \opicon{opmul}{(-.29,-.29)--(.29,.29) (-.29,.29)--(.29,-.29)}{} & \opicon{opdiv}{(-.38,0)--(.38,0)}{(0,.35) circle (.14) (0,-.35) circle (.14)} & \opicon{opadd}{(-.38,0)--(.38,0) (0,-.38)--(0,.38)}{} & \opicon{opsub}{(-.38,0)--(.38,0)}{} & \opicon{opmul}{(-.29,-.29)--(.29,.29) (-.29,.29)--(.29,-.29)}{} & \opicon{opdiv}{(-.38,0)--(.38,0)}{(0,.35) circle (.14) (0,-.35) circle (.14)} \\
\midrule
log($y$) & \cellcolor{hblue!2}0.10 & \cellcolor{hblue!2}0.11 & \cellcolor{hblue!2}0.09 & \cellcolor{hblue!1}0.08 & \cellcolor{hblue!2}0.12 & \cellcolor{hblue!2}0.12 & \cellcolor{hblue!2}0.10 & \cellcolor{hblue!2}0.11 & 0.00 & 0.00 & 0.00 & \cellcolor{horange!1}0.01 & 0.00 & 0.00 & 0.00 & 0.00 \\
linear($y$) & \cellcolor{hblue!2}0.10 & \cellcolor{hblue!2}0.11 & \cellcolor{hblue!2}0.10 & \cellcolor{hblue!1}0.08 & \cellcolor{hblue!3}0.13 & \cellcolor{hblue!3}0.13 & \cellcolor{hblue!2}0.11 & \cellcolor{hblue!2}0.12 & 0.00 & 0.00 & 0.00 & \cellcolor{horange!1}0.01 & 0.00 & 0.00 & 0.00 & 0.00 \\
circle & \cellcolor{hblue!4}0.16 & \cellcolor{hblue!5}0.17 & \cellcolor{hblue!4}0.16 & \cellcolor{hblue!3}0.14 & \cellcolor{hblue!4}0.17 & \cellcolor{hblue!5}0.17 & \cellcolor{hblue!4}0.17 & \cellcolor{hblue!4}0.16 & 0.00 & 0.00 & 0.00 & \cellcolor{horange!2}0.02 & 0.00 & 0.00 & 0.00 & 0.00 \\
normal helix & \cellcolor{hblue!9}0.26 & \cellcolor{hblue!9}0.26 & \cellcolor{hblue!13}0.32 & \cellcolor{hblue!11}0.29 & \cellcolor{hblue!9}0.26 & \cellcolor{hblue!10}0.27 & \cellcolor{hblue!12}0.30 & \cellcolor{hblue!11}0.29 & \cellcolor{horange!1}0.01 & \cellcolor{horange!2}0.02 & \cellcolor{horange!1}0.01 & \cellcolor{horange!4}0.04 & \cellcolor{horange!2}0.02 & \cellcolor{horange!2}0.02 & \cellcolor{horange!1}0.01 & \cellcolor{horange!1}0.01 \\
place-scaled circle & \cellcolor{hblue!33}0.56 & \cellcolor{hblue!35}0.57 & \cellcolor{hblue!27}0.49 & \cellcolor{hblue!18}0.38 & \cellcolor{hblue!26}0.48 & \cellcolor{hblue!26}0.48 & \cellcolor{hblue!20}0.41 & \cellcolor{hblue!18}0.38 & \cellcolor{horange!1}0.01 & \cellcolor{horange!1}0.01 & 0.00 & \cellcolor{horange!2}0.02 & \cellcolor{horange!1}0.01 & \cellcolor{horange!1}0.01 & 0.00 & 0.00 \\
polynomial & \cellcolor{hblue!5}0.18 & \cellcolor{hblue!5}0.19 & \cellcolor{hblue!7}0.22 & \cellcolor{hblue!6}0.21 & \cellcolor{hblue!5}0.19 & \cellcolor{hblue!5}0.19 & \cellcolor{hblue!7}0.22 & \cellcolor{hblue!7}0.22 & \cellcolor{horange!1}0.01 & \cellcolor{horange!2}0.02 & \cellcolor{horange!3}0.03 & \cellcolor{horange!3}0.03 & \cellcolor{horange!1}0.01 & \cellcolor{horange!1}0.01 & \cellcolor{horange!2}0.02 & \cellcolor{horange!3}0.03 \\
cubic B-spline & \cellcolor{hblue!5}0.18 & \cellcolor{hblue!5}0.19 & \cellcolor{hblue!7}0.22 & \cellcolor{hblue!6}0.21 & \cellcolor{hblue!5}0.19 & \cellcolor{hblue!5}0.19 & \cellcolor{hblue!7}0.22 & \cellcolor{hblue!7}0.22 & \cellcolor{horange!1}0.01 & \cellcolor{horange!2}0.02 & \cellcolor{horange!4}0.04 & \cellcolor{horange!6}0.06 & \cellcolor{horange!1}0.01 & \cellcolor{horange!1}0.01 & \cellcolor{horange!3}0.03 & \cellcolor{horange!6}0.06 \\
\cmidrule(l{2pt}){1-17}
\textbf{place-scaled helix} & \cellcolor{hblue!81}\textbf{0.94} & \cellcolor{hblue!80}\textbf{0.93} & \cellcolor{hblue!81}\textbf{0.94} & \cellcolor{hblue!72}\textbf{0.88} & \cellcolor{hblue!78}\textbf{0.92} & \cellcolor{hblue!77}\textbf{0.91} & \cellcolor{hblue!73}\textbf{0.88} & \cellcolor{hblue!60}\textbf{0.79} & \cellcolor{horange!77}\textbf{0.81} & \cellcolor{horange!78}\textbf{0.82} & \cellcolor{horange!15}\textbf{0.16} & \cellcolor{horange!7}\textbf{0.07} & \cellcolor{horange!75}\textbf{0.79} & \cellcolor{horange!71}\textbf{0.75} & \cellcolor{horange!13}\textbf{0.14} & \cellcolor{horange!2}\textbf{0.02} \\
free-period helix & \cellcolor{hblue!84}0.96 & \cellcolor{hblue!84}0.96 & \cellcolor{hblue!84}0.96 & \cellcolor{hblue!80}0.93 & \cellcolor{hblue!81}0.94 & \cellcolor{hblue!80}0.94 & \cellcolor{hblue!79}0.93 & \cellcolor{hblue!72}0.88 & \cellcolor{horange!76}0.80 & \cellcolor{horange!80}0.84 & \cellcolor{horange!16}0.17 & \cellcolor{horange!9}0.10 & \cellcolor{horange!75}0.79 & \cellcolor{horange!73}0.77 & \cellcolor{horange!12}0.13 & \cellcolor{horange!6}0.06 \\
digit category & \cellcolor{hblue!90}1.00 & \cellcolor{hblue!90}1.00 & \cellcolor{hblue!90}1.00 & \cellcolor{hblue!90}1.00 & \cellcolor{hblue!90}1.00 & \cellcolor{hblue!90}1.00 & \cellcolor{hblue!90}1.00 & \cellcolor{hblue!90}1.00 & \cellcolor{horange!80}0.84 & \cellcolor{horange!81}0.85 & \cellcolor{horange!14}0.15 & \cellcolor{horange!9}0.09 & \cellcolor{horange!77}0.81 & \cellcolor{horange!77}0.81 & \cellcolor{horange!10}0.11 & \cellcolor{horange!3}0.03 \\
\bottomrule
\end{tabular}}
\caption{\textbf{IIA Across Tasks and Tokenizers.} We measure the IIA averaged over all the places. The Place-Scaled Helix fit has higher IIA compared to other fits and approaches the geometry-free digit category. Poor IIA for multiplication and division suggests there are additional numerical structures.}
\label{tab:iia_ops_summary}
\end{table}

\section{Future Work}

Our study focuses on the representation of natural numbers distributed across multiple tokens, but extending this analysis to decimals, integers, and fractions could provide a comprehensive understanding of numerical representations. Our token-wise analysis provides a framework for investigating these classes of numerical values. Furthermore, leveraging the numerical structure to design training strategies to improve numerical reasoning is a promising direction for future work.

\section{Conclusion}

We study how autoregressive models represent numbers distributed across multiple tokens. Causal steering reveals that, although the final token correlates with the entire number, it does not causally control the representations at other numerical positions, motivating us to analyze each site independently. Within a 20-dimensional number-aligned subspace, we find that each site follows a helical structure whose periods scale with place as $10^{\gamma p}$. This place-scaled helix consistently provides the best fit and highest intervention accuracy compared with linear, logarithmic, circular, and unscaled-helix baselines across single- and multi-digit tokenizers, LLMs and VLMs, and arithmetic tasks. These results suggest a generalized geometric structure underlying numerical representations in autoregressive models, providing a more interpretable view of how models encode numerical values and offering a basis for further understanding and improving numerical reasoning.

% \subsubsection*{Acknowledgments}
% Use unnumbered third level headings for the acknowledgments. All
% acknowledgments, including those to funding agencies, go at the end of the paper.

\section*{AI Use Statement}
The research questions, hypotheses, experimental design, datasets, and analyses
in this paper are our own. We used an AI assistant (Claude) in a supporting
role: to help render figures from our designs and to polish parts of the
writing. All decisions about the work were made by the authors, and we
reviewed every piece of AI-assisted material. We take full responsibility for
the paper's content.

\section*{Reproducibility Statement}
Sections~3--6 describe the model and tokenizer choices, arithmetic task construction, place-scaled helix basis, DAS subspace learning and intervention procedure, cross-validation protocol, and evaluation metrics.  Appendix~A reports the corresponding analyses for the additional models. The supplementary repository accompanying this submission provides the prompt datasets and generation metadata, model and checkpoint registry, random seeds and experiment configurations, and scripts for activation extraction, causal steering, DAS training, functional-form fitting, IIA evaluation, and figure generation, together with figure-level data and provenance records. Public pretrained checkpoints are referenced by identifier. Large model weights and intermediate activation caches are not redistributed, but the repository documents the required environments and provides cache-or-recompute commands for regenerating them. We will submit the analysis scripts upon acceptance.

\bibliography{iclr2027_conference}
\bibliographystyle{iclr2027_conference}

\appendix
\clearpage
\section{Appendix}

\subsection{Evaluation Setup}
\label{app:eval}

We evaluate four 7--8B models: Molmo2-8B and Qwen2.5-7B-Instruct, whose tokenizers represent individual digits, and Llama3.1-8B and Idefics3-8B-Llama3, whose tokenizers group up to three digits per token. All models receive the same frozen arithmetic examples described in Appendix~\ref{app:datasets}. We use each model's native tokenizer and chat template. 

We analyze the number emitted by the model, $y_{\mathrm{pred}}$, and do not condition the primary analyses on exact-answer correctness. Correctness is recorded separately. Activations are extracted at the position that predicts each answer token, with preceding tokens from the model's generated answer supplied when analyzing later answer positions.

For each answer site and candidate layer, we train a 20-dimensional orthonormal DAS subspace for 500 steps using Adam, a batch size of 32, and a learning rate of $10^{-3}$. The split is made over distinct emitted values: 70\% of the values are used for training and 30\% are held out entirely. IIA is evaluated on 384 randomly sampled base--source pairs, together with full-patch, no-intervention, and random-subspace controls. Structural fits are evaluated using 5-fold held-out $R^2$ over distinct emitted values. Model-specific layers are selected using the causal IIA sweep rather than the structural-fit score.

\subsection{Results on Additional Models}
\label{app:models}

The main paper presents the detailed analysis for Molmo2-8B, which uses a single-digit tokenizer, and Llama3.1-8B, which groups up to three digits per token. Here, we repeat the corresponding analyses for the remaining two models in our evaluation: Qwen2.5-7B-Instruct and Idefics3-8B-Llama3. Qwen2.5 provides an additional single-digit-tokenizer model, while Idefics3 provides an additional grouped-tokenizer vision-language model. Unless stated otherwise, these experiments use the same frozen 9-digit addition examples, evaluation procedure, structural baselines, and causal metrics as the corresponding experiments in the main paper.

The following subsections report three complementary results: the locality of causal steering across numerical places, the emergence of place and value organization across layers, and the relationship between structural fit and causal intervention accuracy.

\FloatBarrier
\subsubsection{Characteristics of Number Representation}
\label{app:characteristics}

\begin{figure}[!htbp]
    % ===== Top row: IDEFICS =====
    \begin{subfigure}[b]{0.35\linewidth}
        \centering
        \includegraphics[width=\linewidth]{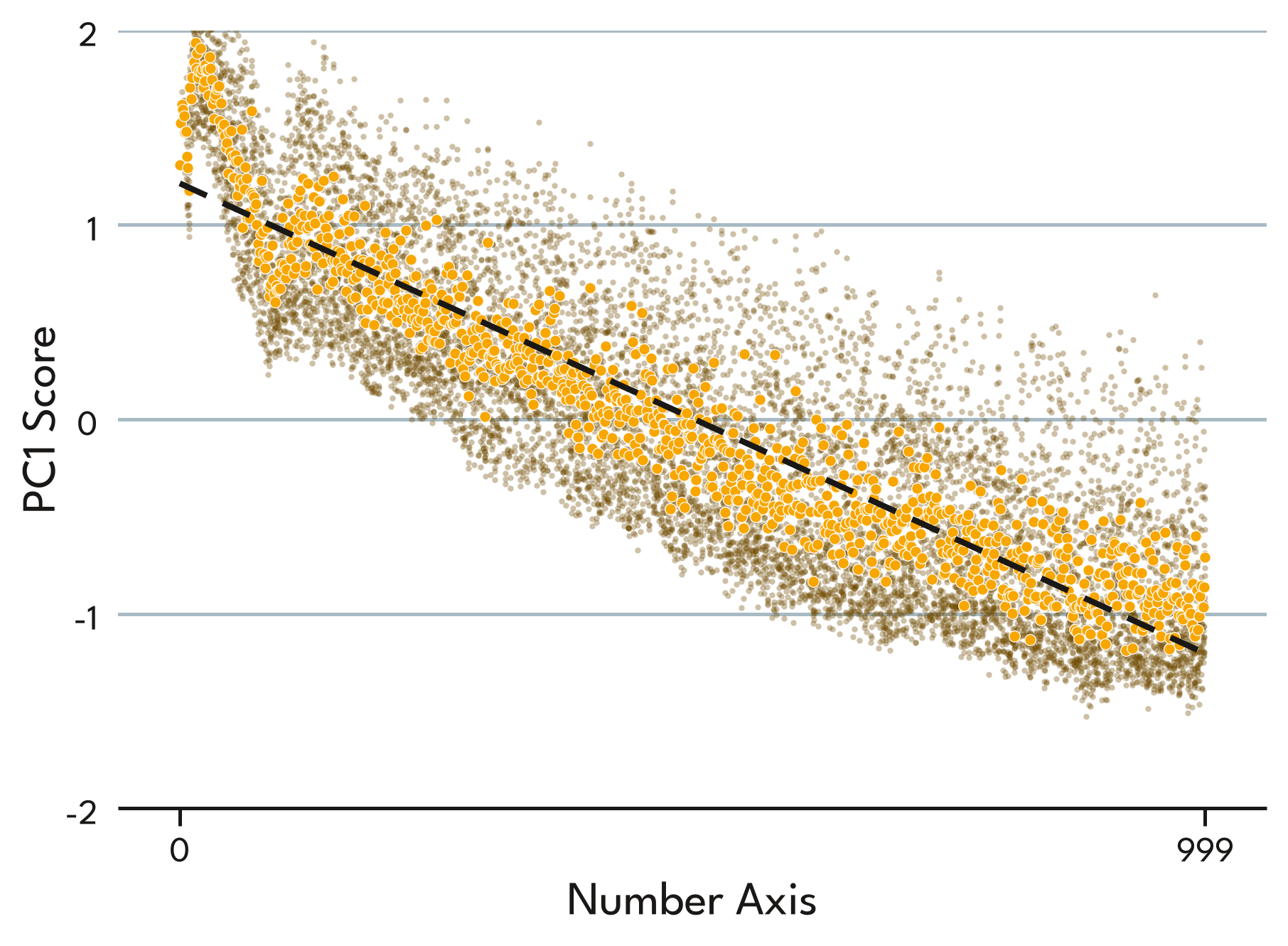}
    \end{subfigure}
    \hfill
    \begin{subfigure}[b]{0.33\linewidth}
        \centering
        \includegraphics[width=\linewidth]{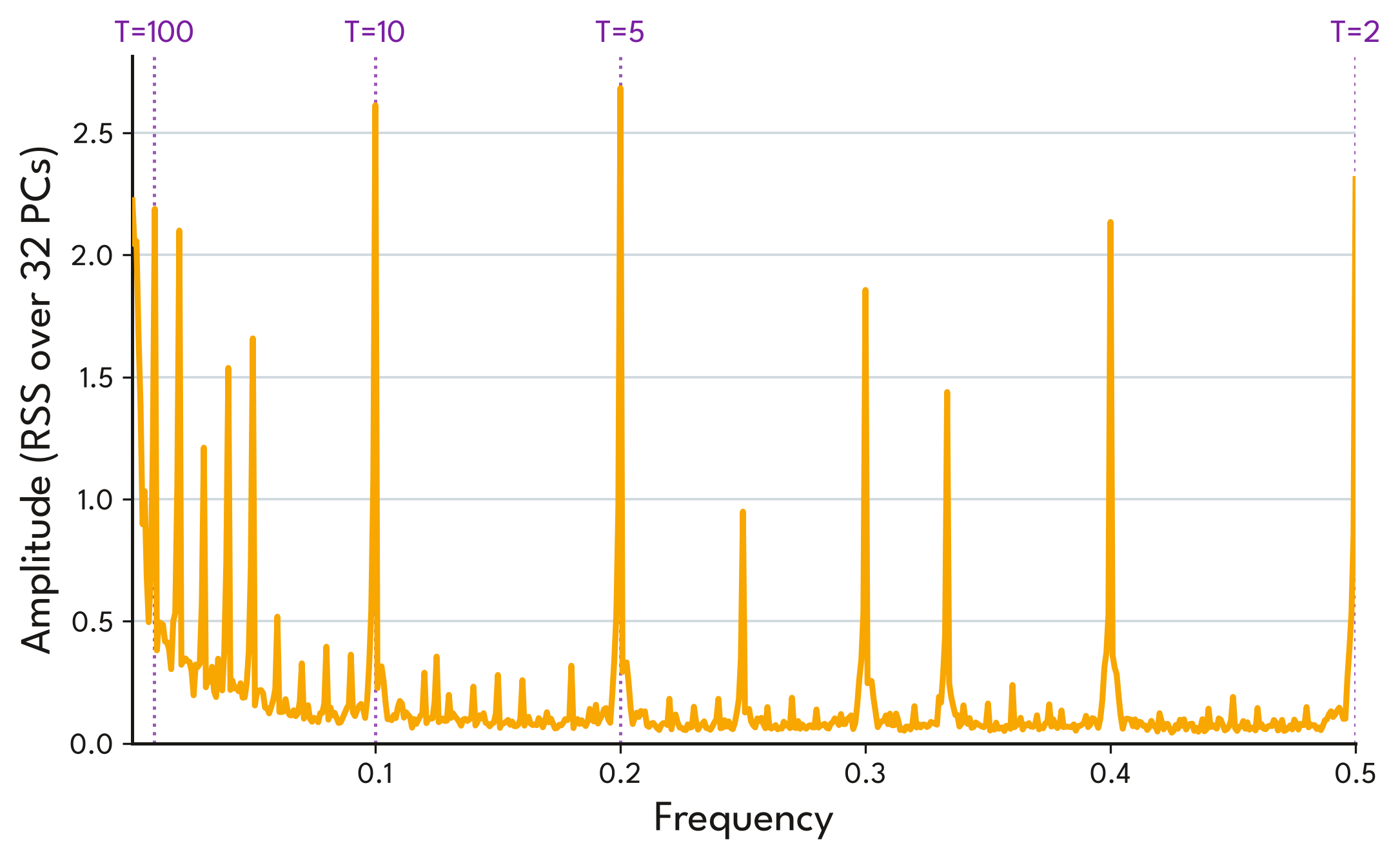}
    \end{subfigure}

    \vspace{0.3em}

    % ===== Bottom row: Qwen =====
    \begin{subfigure}[b]{0.35\linewidth}
        \centering
        \includegraphics[width=\linewidth]{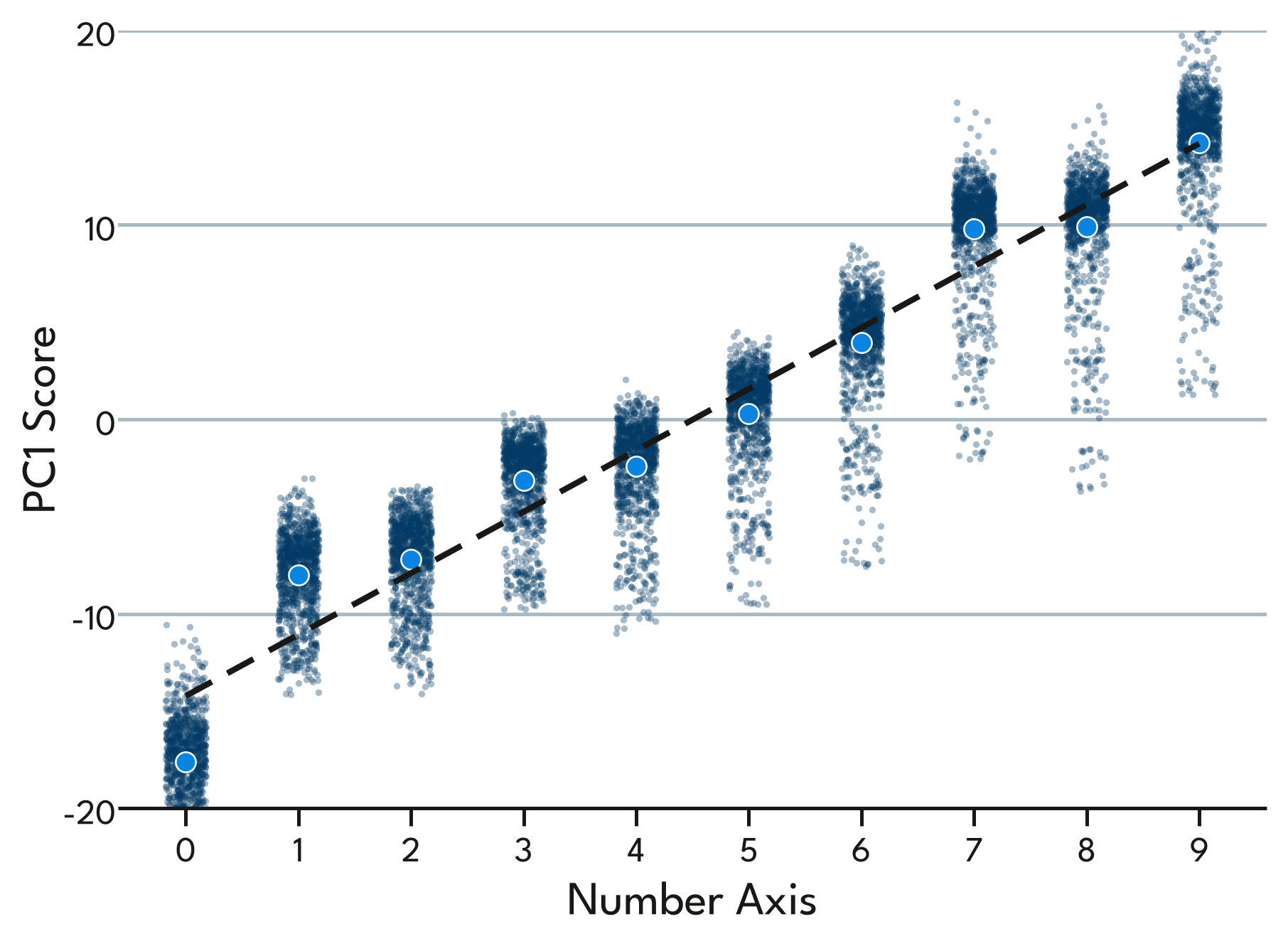}
    \end{subfigure}
    \hfill
    \begin{subfigure}[b]{0.35\linewidth}
        \centering
        \includegraphics[width=\linewidth]{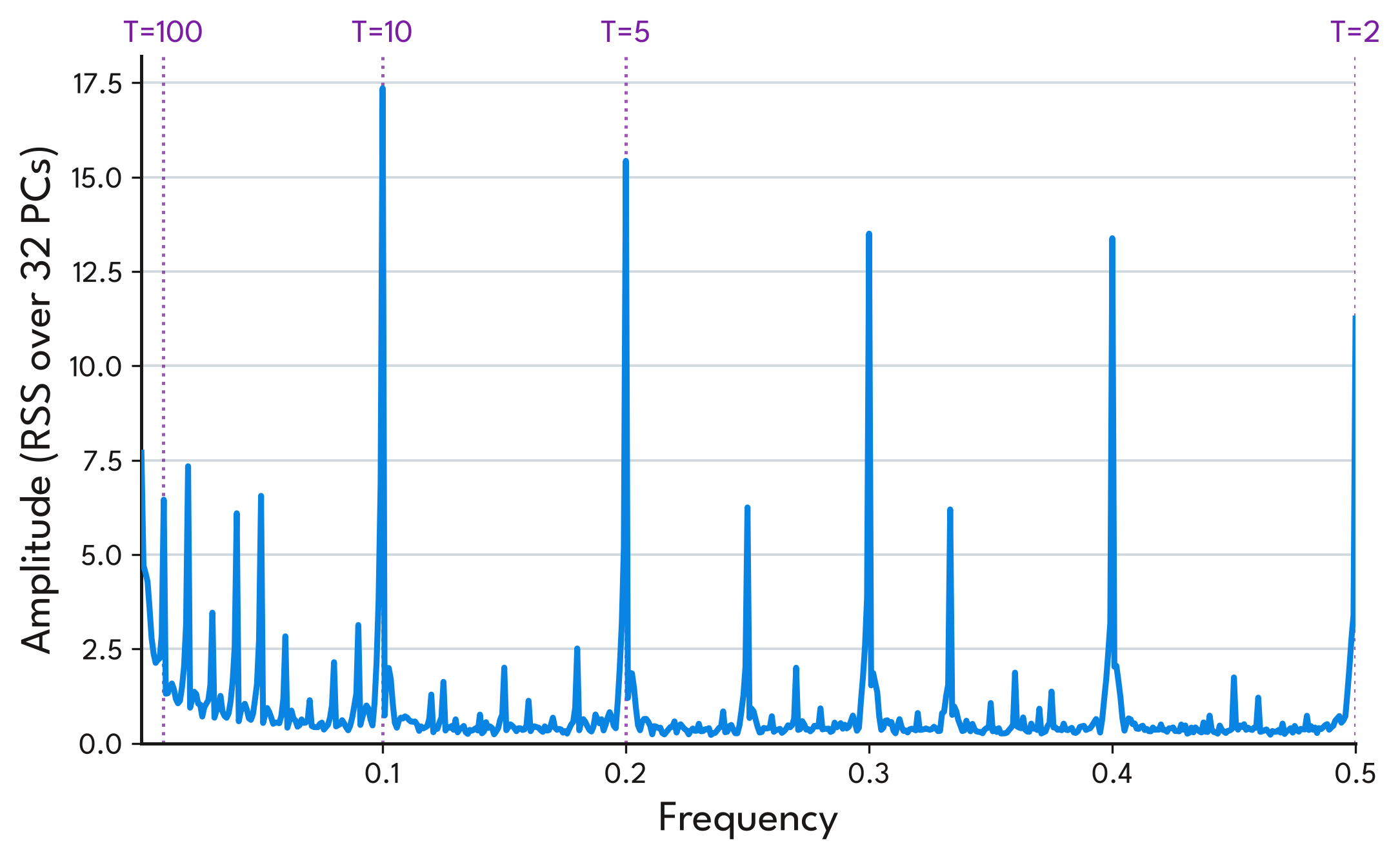}
    \end{subfigure}

    \caption{\textbf{Characteristics of Number Representation.}
    Same analysis as \figno{Fig.~\ref{fig:number_representation}} (\textit{left, mid}) for
    \figno{(\textit{Top})} Idefics3-8B and
    \figno{(\textit{Bottom})} Qwen2.5-7B-Instruct.
    The left column shows the relationship between PC1 and numerical value,
    while the right column shows the corresponding Fourier spectrum.}
    \label{fig:pc_comparison}
\end{figure}

\FloatBarrier
\subsubsection{Steerability across places}
\label{app:steer}

\begin{figure}[!htbp]
  \centering
  \includegraphics[width=0.38\linewidth]
  {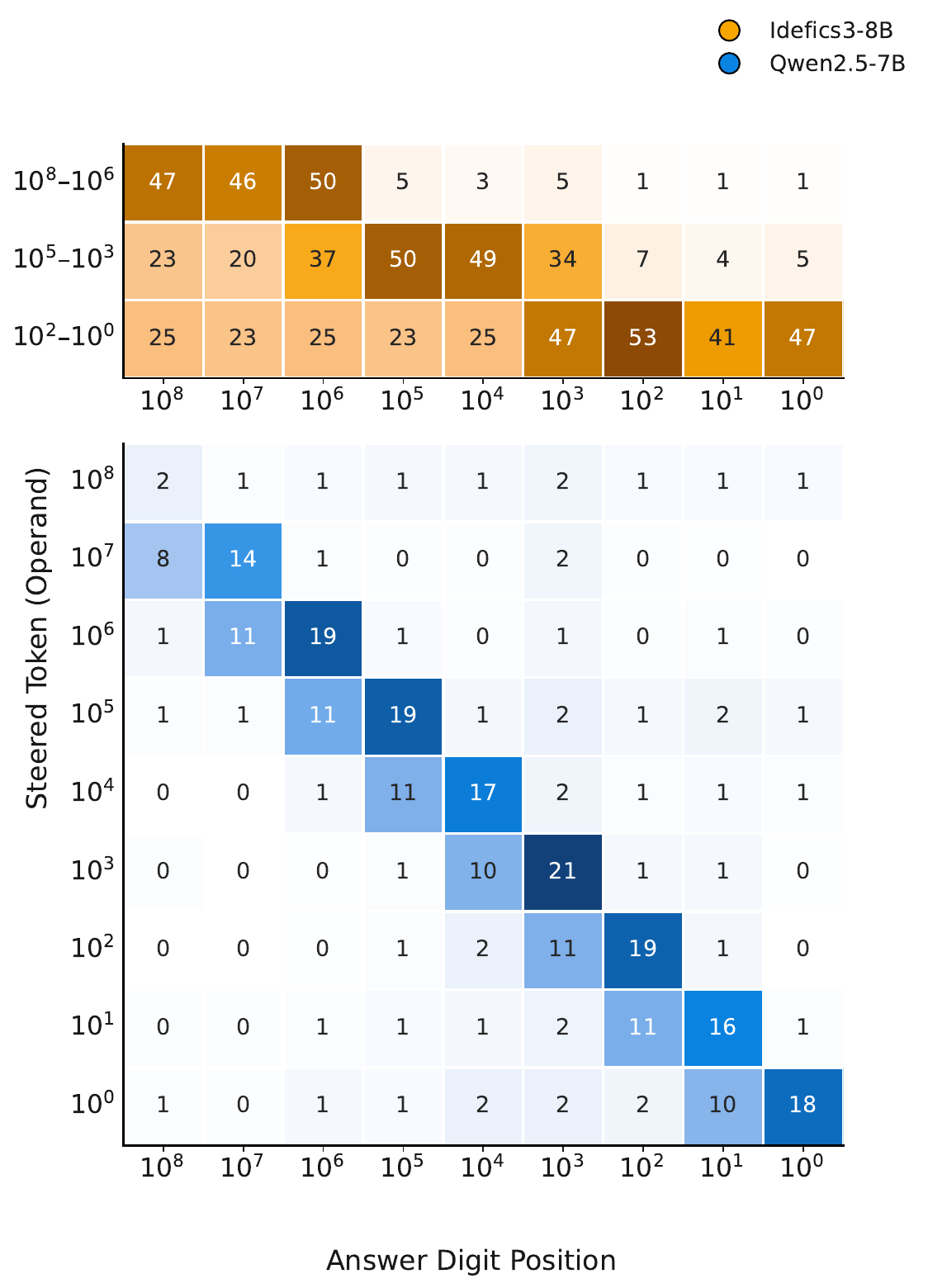}
  \captionof{figure}{\textbf{Steerability on additional models.} Same experiment as \figno{\textit{Fig.~\ref{fig:number_representation}}} (\textit{right}). We steer one token of operand $a$ at layer 3 along its digit axis and record which places of the answer change. (\textit{Top}) Idefics3-8B, three digits per token. (\textit{Bottom}) Qwen2.5-7B-Instruct, one digit per token. In both models the steered token's own place and the place to its left change, because of carry over. Idefics3 restates the full equation before answering, so we read its answer after the ``$=$'' sign and drop pushes where the operand is no longer read at 9 digits, as for Molmo2. On Idefics3 pushing the units token also moves the higher places in about a quarter of the pushes, which we do not see on Llama3.1. On Qwen2.5 the operand is steerable at every layer up to 20 and not at all from layer 23, consistent with \figno{\textit{Fig.~\ref{fig:steeroperand}}}.}
  \label{fig:supp_steer}
\end{figure}

We repeat the steering experiment of \figno{\textit{Fig.~\ref{fig:number_representation}}} (\textit{right}) on the two additional models, shown in \figno{\textit{Fig.~\ref{fig:supp_steer}}}.

\FloatBarrier
\subsubsection{Clustering of place and value}
\label{app:place_value}

We repeat the analysis of \figno{\textit{Fig.~\ref{fig:multi_token}}} on the answer tokens of Qwen2.5 in \figno{\textit{Fig.~\ref{fig:supp_place_value_qwen}}} and of Idefics3 in \figno{\textit{Fig.~\ref{fig:supp_place_value_idefics}}}. Since the main paper shows this analysis only on Molmo2, we also show it for Llama3.1 in \figno{\textit{Fig.~\ref{fig:supp_place_value_llama}}}, to compare the base LM against Idefics3 which is built on it.

\begin{center}
\begin{minipage}{\linewidth}
  \centering
  \includegraphics[width=\linewidth]{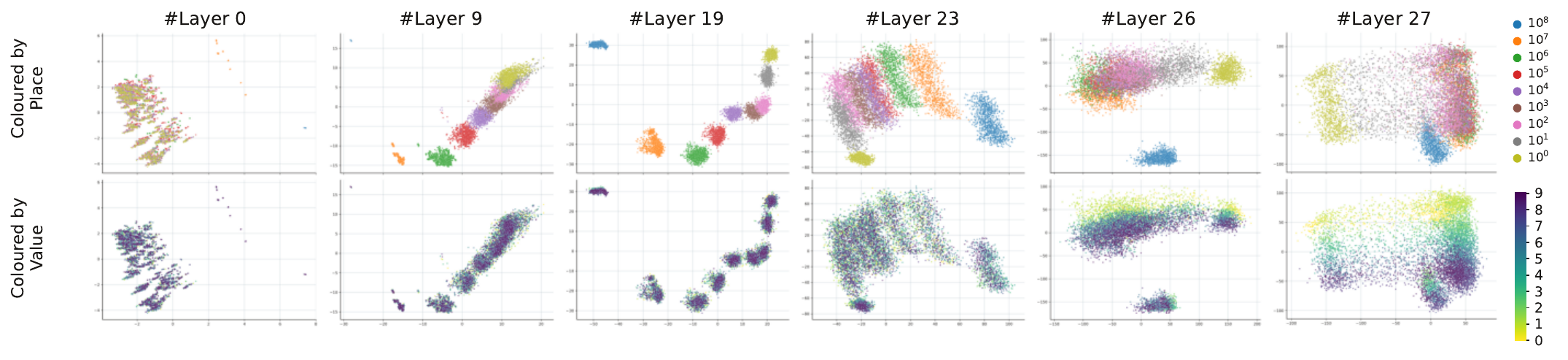}
  \captionof{figure}{\textbf{Clustering of Place and Value on Qwen2.5-7B-Instruct.} Same analysis as \figno{\textit{Fig.~\ref{fig:multi_token}}}, on the answer tokens. The place clusters form by layer~9 and stay separated up to layer~22, while the value within each cluster is at chance ($\eta^2$ for place rises from $0.39$ to $0.91$, value stays at $0.01$). The value structure appears abruptly at layer~23 and overtakes place at layer~26, showing the same late formation of the number structure as Molmo2.}
  \label{fig:supp_place_value_qwen}
\end{minipage}
\end{center}

\begin{center}
\begin{minipage}{\linewidth}
  \centering
  \includegraphics[width=\linewidth]{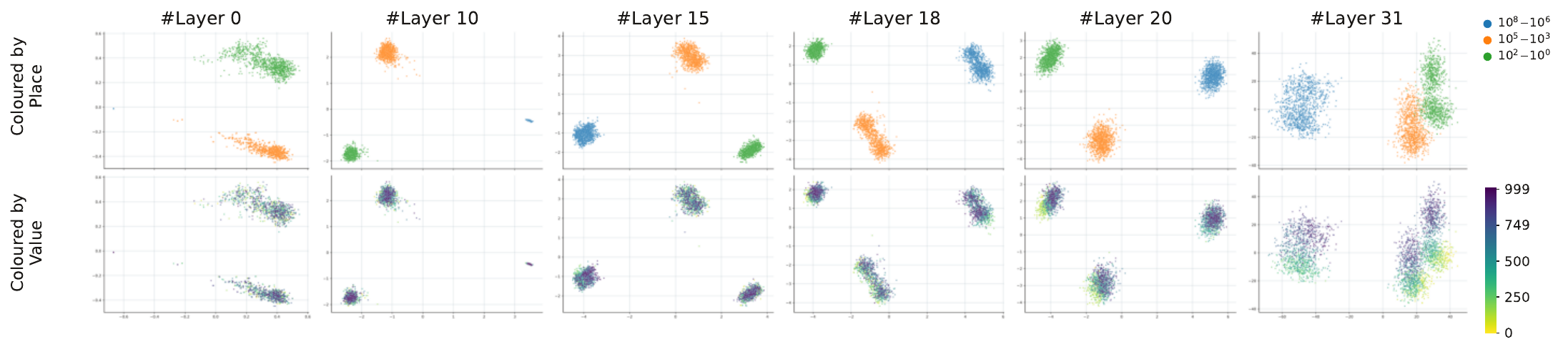}
  \captionof{figure}{\textbf{Clustering of Place and Value on Idefics3-8B.} Same analysis on a multi-digit tokenizer, where a 9-digit answer is three tokens. Each token forms its own place cluster, and the value inside a cluster is the 3-digit group ($0$--$999$) that the token holds. The three place clusters are separated from the first layers and stay separated throughout ($\eta^2$ for place is $0.70$ at layer~0 and above $0.83$ from layer~2 to~14). The value within each cluster stays flat up to layer~17 and then forms sharply, with the within-cluster $\eta^2$ for value going from $0.64$ at layer~17 to $0.78$, $0.90$ and $0.95$ at layers~18, 19 and~20, where it also overtakes place. This is the same layer at which steering the operand stops changing the answer on this model, so the value structure is formed exactly where the model hands over from reading the operands to writing the answer.}
  \label{fig:supp_place_value_idefics}
\end{minipage}
\end{center}

\begin{center}
\begin{minipage}{\linewidth}
  \centering
  \includegraphics[width=\linewidth]{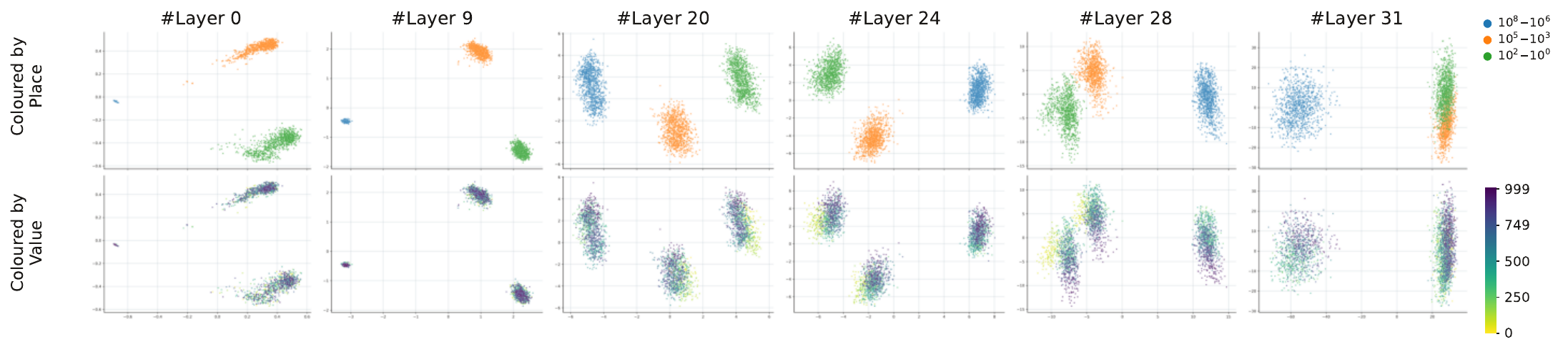}
  \captionof{figure}{\textbf{Clustering of Place and Value on Llama3.1-8B.} Same analysis as \figno{\textit{Fig.~\ref{fig:supp_place_value_idefics}}}, on the base LM of Idefics3 without the vision encoder. The three place clusters are separated from the first layer and stay separated throughout ($\eta^2$ for place is $0.70$ at layer~0 and above $0.84$ from layer~2 to~14). The value within each cluster stays flat up to layer~17 and then forms sharply, with the within-cluster $\eta^2$ for value going from $0.66$ at layer~17 to $0.79$, $0.92$ and $0.96$ at layers~18, 19 and~20, and value overtakes place at layer~19. The value structure is therefore formed at the same layers in Llama3.1 and Idefics3, which again suggests that the vision modality doesn't change the number representation. Unlike Idefics3, the place clusters separate further again in the last layers, with $\eta^2$ for place rising from $0.42$ at layer~24 to $0.78$ at layer~31 as the leading token moves away from the other two.}
  \label{fig:supp_place_value_llama}
\end{minipage}
\end{center}

\subsubsection{Emergence of Causality}
\begin{figure}[!htbp]
    \centering
    \includegraphics[width=\linewidth]{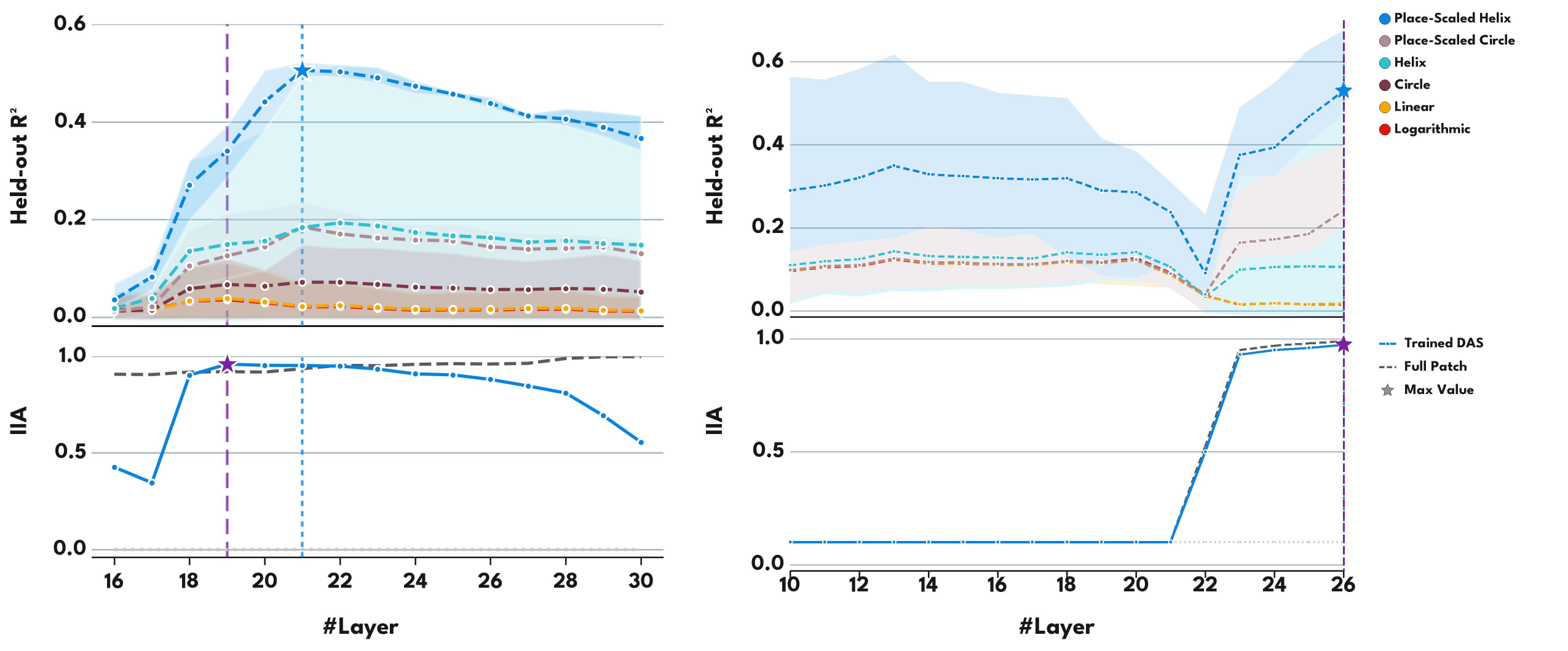}
    \caption{\textbf{Emergence of Causality.}
    This is the same plot as \figno{\textit{Fig.~\ref{fig:layerfit}}}. Place-Scaled Helix shows better fit compared to other structures and reaches maximum for (\blue{\textit{Left}}) Idefics3-8B at layers 20--22 and (\blue{\textit{Right}}) Qwen2.5-7B-Instruct at layer 26.}
    \label{fig:layerfit2}
\end{figure}

We repeat the layer-wise analysis from Fig.~\ref{fig:layerfit} for the two additional models. For each layer, we report the held-out $R^2$ of the candidate structures together with the trained-DAS IIA and full-patch ceiling. As shown in Fig.~\ref{fig:layerfit2}, the Place-Scaled Helix provides the strongest fit and becomes causally relevant in the later layers. This transition occurs around layers 20--22 for Idefics3-8B and reaches its maximum at layer 26 for Qwen2.5-7B-Instruct, consistent with the emergence pattern observed for the models in the main paper.
\label{app:causality}

\subsection{Noisy subspace Alignment.}
\label{app:alignment}

 PCA and a full-d fit are shaped by everything that varies in the residual stream, not just the number. A DAS subspace is trained causally on the digit, so it shouldn't be. To test this, we pair each clean prompt with a noisy copy. The copy keeps the same operands and the same question, but two unrelated distractors come first: one random image from Holocount dataset \cite{holocount} and six sentences of prose with no numbers in them. Any drop in R² from clean to noisy therefore measures how much a method depends on variation that has nothing to do with the task.

- \textbf{Clean}: "Answer with only the number, nothing else. What is 162+385 = "

- \textbf{Noisy}: [image] "Candles flickered on the table as the guests arrived. Rain drifted across the valley while the shepherd gathered his flock. … The weaver pulled the thread tight and admired the pattern.  Answer with only the number, nothing else. What is 162+385 = "

% ---- Sections for Mukil to fill. Uncomment when content exists.
%
% \subsection{Variance within Place Clusters}
% \label{app:variance}
% rho_L vs layer on Molmo2, referenced in Sec. 3.3.
%
% \subsection{Subspection Selection}
% \label{app:subspace}
% DAS vs PCA vs full for k in {1,5,20,100}, referenced in Fig. 6 caption.
%
% \subsection{Effect of Masking Vision Features}
% \label{app:masking}
% fit with image->text attention masked, referenced in Sec. 3.4.
\subsection{Dataset Construction and Preprocessing}
\label{app:datasets}

All arithmetic datasets are generated synthetically using seed 13 and frozen so that every model receives the same examples. Each CSV row contains a unique identifier, operands $a$ and $b$, target answer, answer width, and complete prompt. The accompanying metadata records the generation parameters, sample statistics, and a SHA-256 checksum. Text experiments use the template
\texttt{Answer with only the number, nothing else. What is \{a\}$\circ$\{b\} = },
where $\circ$ denotes the arithmetic operation.

\paragraph{Addition.}
The 3-digit addition set contains 7,955 prompts covering 800 sums from 200 to 999. Both operands are 3-digit numbers, and up to ten distinct ordered operand pairs are sampled without replacement for each sum. The primary multi-token dataset contains 1,000 distinct 9-digit sums sampled without replacement. Both operands are constrained to be 9-digit numbers: for each answer $y$, operand $a$ is sampled from the feasible range and $b=y-a$. Each answer occurs exactly once.

\paragraph{Other arithmetic operations.}
The cross-operation experiments use 1,000 9-digit subtraction examples and 1,000 multiplication and division examples with 6-digit answers. For subtraction, both operands are 9-digit numbers satisfying $a-b=y$. For multiplication and division, target answers are constructed so that the digit distribution is approximately uniform at every decimal place. For multiplication, a divisor $b\in[2,99]$ of $y$ is selected and $a=y/b$. For division, $b\in[2,99]$ is selected and $a=yb$, ensuring that every division is exact. One- and two-digit values of $b$ are balanced whenever feasible.

\paragraph{Noise and image variants.}
The noisy addition set is paired one-to-one with the 9-digit addition set and preserves the sample identifier, operands, and answer. Each prompt is augmented with one randomly selected HoloCount images \cite{holocount} and six sentences sampled without replacement from a bank of 40 number-free distractor sentences. Thus, the clean and noisy conditions differ only in task-irrelevant visual and textual context.

For the modality experiments, numbers are rendered as centered black text on a $768\times768$ white canvas using DejaVu Sans Mono. The 9-digit readout condition displays operand $a$ alone and asks the model to return the number in the image; the original addition result is retained separately in the metadata. An analogous 3-digit condition is used for Idefics3, which does not reliably read 9-digit numbers from images. Images are square-padded and resized before being passed through the model-specific vision processor.

Rows are retained according to the answer width required by each experiment. Model correctness is recorded separately and is not used as a general selection criterion; the representation analyses use the number actually emitted by the model.

\end{document}